\documentclass[final,3p,nopreprintline]{elsarticle}

\usepackage{amsthm}

\theoremstyle{plain} % italic body
\newtheorem{theorem}{Theorem}[section]

\theoremstyle{definition} % normal font body

\theoremstyle{remark} % normal font + no italic
\newtheorem{remark}[theorem]{Remark}

\usepackage{amssymb}
\usepackage{amsmath}
\usepackage[T1]{fontenc}
\usepackage{mathtools}
\usepackage{amsfonts}
\usepackage{bm}
\usepackage{algorithm}
\usepackage{algpseudocode}
\usepackage{enumitem}
\usepackage{booktabs}

\usepackage{graphicx}
\usepackage{xcolor}
\usepackage{subcaption}
\usepackage{makecell}
\usepackage{multirow}
\usepackage{array}
\usepackage{float}
\usepackage{placeins}
\usepackage{tikz}
\usetikzlibrary{positioning,fit,backgrounds,calc,arrows.meta}

\usepackage{lineno}
\usepackage{geometry}
\usepackage[colorlinks=true, linkcolor=blue, citecolor=blue, urlcolor=blue]{hyperref}

\DeclareRobustCommand{\meetingrev}[1]{\textcolor{black}{#1}}
\newcommand{\best}[1]{\textbf{#1}}
\newcommand{\relltwo}{relative $L^2$ error}

\journal{Journal of Computational Physics}
\begin{document}
\begin{frontmatter}

\title{MoE-DeepMONet: A mixture-of-experts deep operator network for multi-operator learning of partial differential equations with conformalized uncertainty quantification}

\author[label1]{Haoguang Wang}
\ead{wang6411@purdue.edu}
\author[label1]{Bongseok Kim}
\ead{kim4853@purdue.edu}
\author[label2]{Christian Moya}
\ead{cmoyacal@purdue.edu}
\author[label1,label2]{Guang Lin\corref{cor1}}
\cortext[cor1]{Corresponding author}
\ead{guanglin@purdue.edu}

\affiliation[label1]{organization={Purdue University, School of Mechanical Engineering},
            city={West Lafayette},
            postcode={47907},
            state={IN},
            country={United States}}

\affiliation[label2]{organization={Purdue University, Department of Mathematics},
            city={West Lafayette},
            postcode={47907},
            state={IN},
            country={United States}}

%% Abstract
\begin{abstract}
%\linenumbers
Many engineering workflows require fast surrogate predictions for several governing equations at once, for example diffusion, transport, and reaction models that act on the same initial field.
Training one deep operator network (DeepONet) per equation is the standard practice, but the number of parameters grows linearly with the number of equations and no learned features are shared between them.
We propose MoE-DeepMONet, a multi-operator DeepONet conditioned on the index and physical parameters of each partial differential equation (PDE). A shared branch network encodes the input function, and the three operators within each PDE group draw their basis functions from a common bank of trunk experts.
The PDE information determines how these experts are modulated through feature-wise linear modulation (FiLM) and how they are mixed by a gating network, and a PDE-specific projection couples the shared branch coefficients with the mixed basis.
With a fixed bank of experts, adding an equation to the point-prediction model requires only an embedding vector and a projection matrix.
Across three groups of two-dimensional PDEs (diffusion--advection, advection--diffusion--reaction and Allen--Cahn, and heat--wave--Burgers), MoE-DeepMONet used about one third of the combined parameters of the separately trained DeepONets. Based on the mean errors over three training seeds, its relative $L^2$ error averaged over operators was 8.1--42.9\% lower than that of the separately trained models. The multi-operator learning with distributed neural operators (MODNO) baseline had nearly the same number of parameters as MoE-DeepMONet and a higher mean relative $L^2$ error in each group.
For uncertainty quantification, conformalized quantile regression yields prediction intervals whose empirical \meetingrev{pointwise} coverage lies between 94.4\% and 95.4\% for a nominal level of 95\% on all nine operators.
\end{abstract}

%% Keywords

\end{frontmatter}

%% main text
\section{Introduction}
\label{sec:intro}

%\linenumbers

Operator learning approximates the solution operator of a differential equation, that is, the map from an input function such as an initial condition, a forcing term, or a coefficient field to the corresponding solution~\cite{kovachki2023neuraloperator}.
The deep operator network (DeepONet)~\cite{lu2021deeponet}, built on the universal approximation theorem for operators of Chen and Chen~\cite{chen1995operator}, represents the solution as an inner product between a branch network that encodes the input function and a trunk network that evaluates basis functions at query coordinates.
Graph neural operators~\cite{li2020gno}, Fourier neural operators (FNOs)~\cite{li2021fno}, and reduced-basis approaches~\cite{bhattacharya2021model} provide alternative parameterizations, and their relative strengths depend on the problem and data representation~\cite{lu2022comparison}.
Physics-informed variants add the governing equations to the training objective~\cite{raissi2019pinn,karniadakis2021pinn,wang2021pideeponet,li2022pino}, and the framework has been extended to stiff differential--algebraic systems and network-structured systems~\cite{le2026physicsguided,le2026graphoperator}.

In most of these works one network is trained for one operator.
In practice, however, an analyst often needs predictions for several related governing equations at once, for example diffusion, transport, and reaction models acting on the same initial field, or the same physical model at different parameter values.
Training a separate DeepONet for each equation is simple and accurate, but the number of parameters grows linearly with the number of operators, and features that the operators have in common, such as the smooth spatial modes of an initial field, are learned again for every operator.
Multi-input and multi-physics extensions such as MIONet~\cite{jin2022mionet}, DeepM\&Mnet~\cite{cai2021deepm}, and multi-task DeepONet~\cite{kumar2025mtdeeponet} share networks across inputs, coupled fields, or related tasks with different source terms and geometries, but they do not address a family of different governing equations.

Multi-operator learning addresses this setting directly.
MODNO~\cite{zhang2024modno} shares one branch network across operators and assigns an independent trunk network to each operator, which keeps operator-specific output bases but still adds one complete trunk per operator.
Weihs et al.~\cite{weihs2025multioperator} proposed the MONet and MNO architectures together with approximation results for operator families, and Zhang et al.~\cite{zhang2026multioperator} combined distributed pretraining with physics-informed fine-tuning.
Another line of work identifies the operator from additional context: PROSE~\cite{liu2024prose,sun2025prosepde} conditions a transformer on symbolic equations, and in-context operator networks~\cite{yang2023icon,yang2024icongeneralization} infer the operator from example input--output pairs.
Within the DeepONet framework, the simplest alternative to separate trunks is a single trunk conditioned on the operator index and the physical parameters, for instance by FiLM~\cite{perez2018film}.
Such a model is compact, but all operators must then share one set of $p$ trunk basis functions, so that improving the basis for one operator can degrade it for another.

Mixture-of-experts (MoE) models~\cite{jacobs1991moe,shazeer2017moe} offer a middle ground between these two extremes: several expert networks are combined by input-dependent gating weights.
MoE ideas have recently entered operator learning, but the gating has been driven by quantities other than the governing equation.
Sharma and Shankar~\cite{sharma2025ensemble} use a partition-of-unity mixture of trunks whose weights depend on the query coordinate, so that experts specialize to spatial subdomains of a single operator; GNOT~\cite{hao2023gnot} applies a similar geometric gating inside a transformer; and Kratsios et al.~\cite{kratsios2024mono} route each input function to one complete neural operator.
A related task-conditioned MoE has been used for inverter transient forecasting~\cite{wang2026mambamoe}, outside operator learning.
None of these models uses the identity of the governing equation and its physical parameters to decide how a shared set of trunk basis functions is combined.

We propose MoE-DeepMONet (mixture-of-experts deep multi-operator network) for jointly learning the solution operators of multiple partial differential equations (PDEs).
To limit the parameter cost of adding an equation, the model shares a bank of trunk experts across operators and uses the operator index and physical parameters to modulate and combine the experts' spatial features.
Compared with a standard DeepONet, the design adds three components to the trunk and one to the coupling between branch and trunk:
(i) a bank of $K$ trunk experts whose basis functions are shared across the operators trained together;
(ii) FiLM layers that scale and shift the features of every expert according to the PDE information;
(iii) a gating network that mixes the experts with weights computed from the same PDE information rather than from the query coordinate; and
(iv) a PDE-specific projection matrix that couples the shared branch coefficients with the mixed trunk basis.
The aim is to obtain the accuracy of operator-specific trunks with a parameter budget that does not grow with a full trunk per operator.
The model shares trunk features across equations and learns how to combine them based on the operator index and physical parameters.
Its benefit is therefore measured empirically, by accuracy at a given number of parameters.
For uncertainty quantification (UQ), we combine the architecture with conformalized quantile regression (CQR)~\cite{romano2019cqr,moya2024conformalized}, which provides prediction intervals with a finite-sample coverage guarantee.

The main contributions of this work are as follows.
\begin{enumerate}[label=(\arabic*)]
  \item \textbf{PDE-informed sharing, modulation, and mixing of trunk experts}: We design a DeepONet trunk in which the operator index and the physical parameters of each PDE determine how a bank of shared experts is modulated by FiLM and how the experts are mixed by a gating network. Operators trained together draw on a common pool of basis functions, with mixture weights determined by the operator index and physical parameters. MoE-DeepMONet contains the single shared FiLM trunk as an exact special case when $K=1$ and recovers the shared-branch architecture with one trunk per operator as a limiting case under the conditions of Remark~\ref{rem:special_cases}.
  \item \textbf{\meetingrev{Operator expandability through} PDE-specific coupling of branch and trunk}: We add a projection matrix for each PDE that re-maps the shared branch coefficients before they are paired with the trunk basis, motivated by the structure of linear evolution operators. \meetingrev{With the expert bank fixed, each new PDE adds one projection matrix and one embedding vector to the point model, or 4,112 parameters in our PDE experiments. MODNO adds a complete trunk for each new PDE.}
  \item \textbf{\meetingrev{Accuracy and parameter efficiency}}: On three groups of two-dimensional PDEs, MoE-DeepMONet reduces the operator-averaged \relltwo{} by 8.1--42.9\% compared with separately trained DeepONets while using about one third of their parameters, and it is more accurate than MODNO with nearly the same number of parameters in all three groups. \meetingrev{Joint training used about half as many optimizer updates as MODNO's alternating schedule.}
  \item \textbf{\meetingrev{Conformal} uncertainty quantification}: \meetingrev{Under exchangeability within each operator, conformalized quantile regression guarantees at least 95\% marginal coverage at each fixed coordinate. Across the nine PDE operators, empirical coverage averaged over test fields and grid points ranged from 94.4\% to 95.4\%.}
\end{enumerate}

The remainder of the paper is organized as follows.
Section~\ref{sec:prelim} reviews operator learning with DeepONet and formulates the multi-operator learning problem.
Section~\ref{sec:method} presents MoE-DeepMONet, analyzes the structure of its trunk basis, and describes training and conformal calibration.
\meetingrev{Section~\ref{sec:experiments} evaluates full-field prediction and conformal uncertainty quantification on three groups of PDEs, then examines architectural choices on the five-operator benchmark.} Section~\ref{sec:conclusion} concludes the paper.

%==================================================================
\section{Preliminaries}
\label{sec:prelim}

\subsection{Operator learning}
\label{sec:operator_learning}

Let $D\subset\mathbb R^{d_x}$ be a bounded domain and let $\mathcal U$ and $\mathcal V$ be Banach spaces of functions defined on domains of interest, for example $\mathcal U\subset C(D)$.
We consider a (possibly nonlinear) operator
\begin{equation}
  \mathcal G:\mathcal U\to\mathcal V,\qquad u\mapsto\mathcal G(u),
  \label{eq:operator}
\end{equation}
such as the map from the initial condition $u(\cdot,0)$ of a PDE to its solution $u(\cdot,t_f)$ at a final time $t_f$.
Operator learning seeks a parametric approximation $\widehat{\mathcal G}$ from $N$ input--output pairs $\{(u^{(i)},\mathcal G(u^{(i)}))\}_{i=1}^{N}$ such that $\widehat{\mathcal G}(u)$ is accurate for inputs that were not seen during training.
In computation, the input function is represented by its values at $N_s$ fixed sensor locations $\{\boldsymbol\xi_s\}_{s=1}^{N_s}$,
\begin{equation}
  \mathbf f=\bigl(u(\boldsymbol\xi_1),\ldots,u(\boldsymbol\xi_{N_s})\bigr)^{\top}\in\mathbb R^{N_s},
  \label{eq:sensors}
\end{equation}
and the output function is evaluated at query points $\mathbf x\in D$.

The theoretical basis for this approximation is the universal approximation theorem for operators.
Let $K_1$ and $K_2$ be compact sets. Chen and Chen~\cite{chen1995operator} showed that, for a continuous operator $\mathcal G$ defined on a compact set $V\subset C(K_1)$ with values in $C(K_2)$, and for any $\epsilon>0$, there exist an integer $p$, a finite set of sensors, and continuous functions $c_\ell$ and $\phi_\ell$, $\ell=1,\ldots,p$, such that
\begin{equation}
  \Bigl|\mathcal G(u)(\mathbf x)-\sum_{\ell=1}^{p}c_\ell\bigl(u(\boldsymbol\xi_1),\ldots,u(\boldsymbol\xi_{N_s})\bigr)\,\phi_\ell(\mathbf x)\Bigr|<\epsilon
  \qquad\text{for all }u\in V,\ \mathbf x\in K_2 .
  \label{eq:chen_chen}
\end{equation}
The expansion separates the dependence on the input function from the dependence on the query coordinate.

Building on this result, DeepONet~\cite{lu2021deeponet} replaces $c_\ell$ and $\phi_\ell$ in Eq.~\eqref{eq:chen_chen} by deep networks.
The branch network $\mathbf b:\mathbb R^{N_s}\to\mathbb R^{p}$ maps the sensor values to coefficients and the trunk network $\mathbf t:\mathbb R^{d_x}\to\mathbb R^{p}$ maps the query point to basis functions:
\begin{equation}
  \widehat{\mathcal G}(\mathbf f)(\mathbf x)
  =\sum_{\ell=1}^{p}b_\ell(\mathbf f)\,t_\ell(\mathbf x)+b_0
  =\mathbf b(\mathbf f)^{\top}\mathbf t(\mathbf x)+b_0 ,
  \label{eq:deeponet}
\end{equation}
where $p$ is the latent width and $b_0\in\mathbb R$ is an optional trainable bias.
Equation~\eqref{eq:deeponet} is a linear expansion of the output in the learned basis $\{t_\ell\}_{\ell=1}^{p}$ with input-dependent coefficients $\{b_\ell(\mathbf f)\}_{\ell=1}^{p}$; the trunk therefore determines the subspace in which all predicted outputs lie.
Given training data $\{(\mathbf f^{(i)},\{(\mathbf x_j^{(i)},y_j^{(i)})\}_{j=1}^{N_q})\}_{i=1}^{N}$\linebreak[2] with $y_j^{(i)}=\mathcal G(u^{(i)})(\mathbf x_j^{(i)})$, the branch and trunk parameters are obtained by minimizing the mean squared error
\begin{equation}
  \mathcal L_{\mathrm{MSE}}
  =\frac{1}{NN_q}\sum_{i=1}^{N}\sum_{j=1}^{N_q}
  \Bigl(\widehat{\mathcal G}(\mathbf f^{(i)})(\mathbf x_j^{(i)})-y_j^{(i)}\Bigr)^2 .
  \label{eq:deeponet_loss}
\end{equation}
To reduce the spectral bias of the trunk toward low frequencies, the query point is often lifted by random Fourier features~\cite{tancik2020fourier},
\begin{equation}
  \Phi(\mathbf x)=\bigl[\mathbf x,\ \sin(\boldsymbol\Omega\mathbf x),\ \cos(\boldsymbol\Omega\mathbf x)\bigr]\in\mathbb R^{d_z},
  \qquad d_z=d_x+2n_\omega,
  \label{eq:fourier_features}
\end{equation}
where $\boldsymbol\Omega\in\mathbb R^{n_\omega\times d_x}$ is sampled once at initialization and kept fixed.
We use this embedding for all trunk networks in this work.

\subsection{Multi-operator learning}
\label{sec:multi_operator}

We now consider a family of $M$ operators,
\begin{equation}
  \mathcal G_m:\mathcal U_m\times\Theta_m\to\mathcal V_m,\qquad (u,\boldsymbol\theta)\mapsto\mathcal G_m(u;\boldsymbol\theta),\qquad m=1,\ldots,M,
  \label{eq:multi_operator}
\end{equation}
where $m$ identifies the governing equation and $\boldsymbol\theta\in\Theta_m$ collects its continuous physical parameters, such as a diffusivity or a wave speed.
Different operators may have different numbers of physical parameters; we embed all of them in a common space $\Theta\subset\mathbb R^{d_\theta}$ by zero padding.
Likewise, an operator-specific encoding maps each native input to a common sensor vector $\mathbf f\in\mathbb R^{N_s}$, so that one branch network can process the inputs of all operators.
The goal of multi-operator learning is a single model
\begin{equation}
  \widehat{\mathcal G}(\mathbf f;m,\boldsymbol\theta)(\mathbf x)\approx\mathcal G_m(u;\boldsymbol\theta)(\mathbf x)
  \label{eq:mo_goal}
\end{equation}
that is trained on data from all $M$ operators.

Two DeepONet-based constructions of Eq.~\eqref{eq:mo_goal} serve as reference points for the method in Section~\ref{sec:method}.
The first shares the branch and keeps one trunk per operator,
\begin{equation}
  \widehat{\mathcal G}(\mathbf f;m,\boldsymbol\theta)(\mathbf x)=\mathbf b(\mathbf f,\boldsymbol\theta)^{\top}\mathbf t^{(m)}(\mathbf x),
  \label{eq:separate_trunks}
\end{equation}
as in MODNO~\cite{zhang2024modno}.
Each operator then has its own basis, but every new operator adds a full trunk network.
The second uses a single trunk conditioned on the operator,
\begin{equation}
  \widehat{\mathcal G}(\mathbf f;m,\boldsymbol\theta)(\mathbf x)=\mathbf b(\mathbf f)^{\top}\mathbf t(\mathbf x;m,\boldsymbol\theta),
  \label{eq:conditioned_trunk}
\end{equation}
which is compact but represents the outputs of all operators with one conditioned family of $p$ basis functions.
MoE-DeepMONet keeps the form of Eq.~\eqref{eq:conditioned_trunk} but constructs the conditioned trunk from a shared bank of experts, as described next.

%==================================================================
\section{Proposed method: MoE-DeepMONet}
\label{sec:method}

\begin{figure}[!htbp]
\centering
\begingroup
\definecolor{ink}{HTML}{202628}
\definecolor{branchInk}{HTML}{25582B}
\definecolor{expertInk}{HTML}{A64C13}
\definecolor{gateInk}{HTML}{3A5F47}
\definecolor{wire}{HTML}{303735}
\definecolor{outFill}{HTML}{F1F1EE}
\definecolor{outLine}{HTML}{647069}
\definecolor{rulegray}{HTML}{AEB7B0}
\colorlet{branchLine}{branchInk!68!white}
\colorlet{branchWash}{branchInk!7!white}
\colorlet{expertLine}{expertInk!72!white}
\colorlet{expertWash}{expertInk!9!white}
\colorlet{gateLine}{gateInk!70!white}
\colorlet{gateWash}{gateInk!8!white}
\normalfont\color{ink}%
\resizebox{\linewidth}{!}{%
\begin{tikzpicture}[
  x=1cm, y=1cm,
  font=\fontsize{9.7}{11.8}\selectfont,
  every node/.style={text=ink},
  panel/.style={rounded corners=4pt, line width=.65pt},
  box/.style={rounded corners=3pt, draw=rulegray, fill=white,
    line width=.7pt, inner xsep=5pt, inner ysep=5pt, align=center},
  heading/.style={font=\fontsize{11.2}{13}\selectfont\bfseries},
  link/.style={-{Stealth[length=1.85mm,width=1.36mm]},draw=wire,
    line width=.80pt, line join=round},
  condition/.style={link,draw=wire},
  feature/.style={link,draw=wire},
  branch/.style={link,draw=wire},
  expert/.style={box,draw=expertLine,minimum width=2.00cm,
    minimum height=.94cm},
]
  \draw[panel,draw=branchLine,fill=branchWash] (0.00,5.28) rectangle (3.58,8.96);
  \draw[panel,draw=rulegray,fill=white]   (3.87,-.31) rectangle (16.40,8.96);
  \node[heading,text=branchInk] at (1.79,8.57) {Shared branch};
  \node[heading] at (10.13,8.57) {Conditioned mixture-of-experts trunk};
  \node[box,draw=branchLine,minimum width=2.95cm] (input) at (1.79,7.70)
    {Input samples\\[-1pt]$\mathbf f$};
  \node[box,draw=branchLine,minimum width=2.95cm] (branchout) at (1.79,5.94)
    {Branch encoder\\[-1pt]$\mathbf b(\mathbf f)$};
  \draw[branch] (input) -- (branchout);
  \node[box,draw=branchInk,fill=branchWash,minimum width=3.44cm] (proj) at (1.79,2.70)
    {\textbf{Operator-specific}\\[-1pt]\textbf{projection}\\[3pt]
     $\tilde{\mathbf b}_m(\mathbf f)=\mathbf P_m^\top\mathbf b(\mathbf f)$};
  \draw[branch] (branchout) -- (proj);
  \node[box,minimum width=3.20cm] (query) at (6.37,7.74)
    {Query coordinate $\mathbf x$};
  \node[box,minimum width=2.38cm] (op) at (10.80,7.74) {Operator ID $m$};
  \node[box,minimum width=3.28cm] (params) at (14.18,7.74)
    {Physical parameters $\boldsymbol\theta$};
  \node[box,minimum width=3.20cm] (fourier) at (6.37,6.10)
    {Fourier features\\[-1pt]$\mathbf z=\Phi(\mathbf x)$};
  \node[box,fill=gateWash,draw=gateLine,minimum width=5.63cm] (cond) at (12.53,6.10)
    {Condition embedding\\[-1pt]
     $\mathbf v_m \equiv \mathbf v(m,\boldsymbol\theta)
      =\mathbf e_m+\mathbf e_\theta(\boldsymbol\theta)$};
  \draw[link] (query.south) -- (fourier.north);
  \draw[condition] (op.south) -- (op.south |- cond.north);
  \draw[condition] (params.south) -- (params.south |- cond.north);
  \draw[panel,draw=expertLine,fill=expertWash] (4.18,2.17) rectangle (12.19,4.55);
  \node[heading,text=expertInk] at (8.18,4.16) {Shared FiLM experts};
  \node at (8.18,3.65)
    {$\mathbf t_k=\boldsymbol\gamma_k(\mathbf v_m)\odot
      \boldsymbol\psi_k(\mathbf z)+\boldsymbol\beta_k(\mathbf v_m)$};
  \node[expert] (eone) at (5.41,2.80)
    {\textbf{Expert 1}\\[-1pt]$\mathbf t_1(\mathbf z,\mathbf v_m)$};
  \node[expert] (etwo) at (7.68,2.80)
    {\textbf{Expert 2}\\[-1pt]$\mathbf t_2(\mathbf z,\mathbf v_m)$};
  \node[text=expertInk] at (9.38,2.80) {$\cdots$};
  \node[expert] (elast) at (10.91,2.80)
    {\textbf{Expert $K$}\\[-1pt]$\mathbf t_K(\mathbf z,\mathbf v_m)$};
  \node[box,draw=gateLine,fill=gateWash,minimum width=3.23cm,
        minimum height=1.36cm] (gate) at (14.34,3.51)
    {\textcolor{gateInk}{\textbf{Soft gate}}\\[2pt]
     $\mathbf g(\mathbf v_m;\tau)$\\[-1pt]
     $=\operatorname{softmax}(\mathbf W_g\mathbf v_m/\tau)$};
  \draw[link] (fourier.south) -- (6.37,4.55);
  \draw[condition] (cond.south -| 10.56,0) -- (10.56,4.55);
  \draw[condition] (cond.south -| gate.north) -- (gate.north);
  \node[box,draw=expertInk,fill=expertWash,minimum width=6.35cm,minimum height=.94cm]
    (mix) at (8.19,.48)
    {\textcolor{expertInk}{\textbf{Gate-weighted sum}}\\[2pt]
     $\mathbf t(\mathbf x;m,\boldsymbol\theta)=
       \sum_{k=1}^{K}g_k\,\mathbf t_k$};
  \coordinate (turn) at (0,1.64);
  \coordinate (leftport) at ($(mix.north)+(-1.60,0)$);
  \coordinate (rightport) at ($(mix.north)+(1.60,0)$);
  \draw[feature] (eone.south) -- (eone.south |- turn)
    -- (leftport |- turn) -- (leftport);
  \draw[feature] (etwo.south) -- (etwo.south |- mix.north);
  \draw[feature] (elast.south) -- (elast.south |- turn)
    -- (rightport |- turn) -- (rightport);
  \draw[condition] (gate.south) |- (mix.east);
  \node[fill=white,inner sep=1.5pt,text=gateInk] at (12.76,.73)
    {$g_1,\ldots,g_K$};
  \node[box,draw=outLine,fill=outFill,minimum width=8.05cm,minimum height=.94cm]
    (out) at (8.19,-1.53)
    {\textbf{Standardized prediction}\\[2pt]
     $\widehat{\mathcal G}(\mathbf f;m,\boldsymbol\theta)(\mathbf x)
       =\tilde{\mathbf b}_m(\mathbf f)^\top\mathbf t(\mathbf x;m,\boldsymbol\theta)$};
  \draw[branch] (proj.south) |- (out.west);
  \draw[feature] (mix.south) -- (out.north);
\end{tikzpicture}%
}
\endgroup
\caption{Architecture of MoE-DeepMONet. \meetingrev{The operator index $m$ selects the branch projection $\mathbf P_m$, and the condition vector $\mathbf v_m=\mathbf v(m,\boldsymbol\theta)$ controls the FiLM modulation and mixing weights of the shared trunk experts.}}
\label{fig:architecture}
\end{figure}
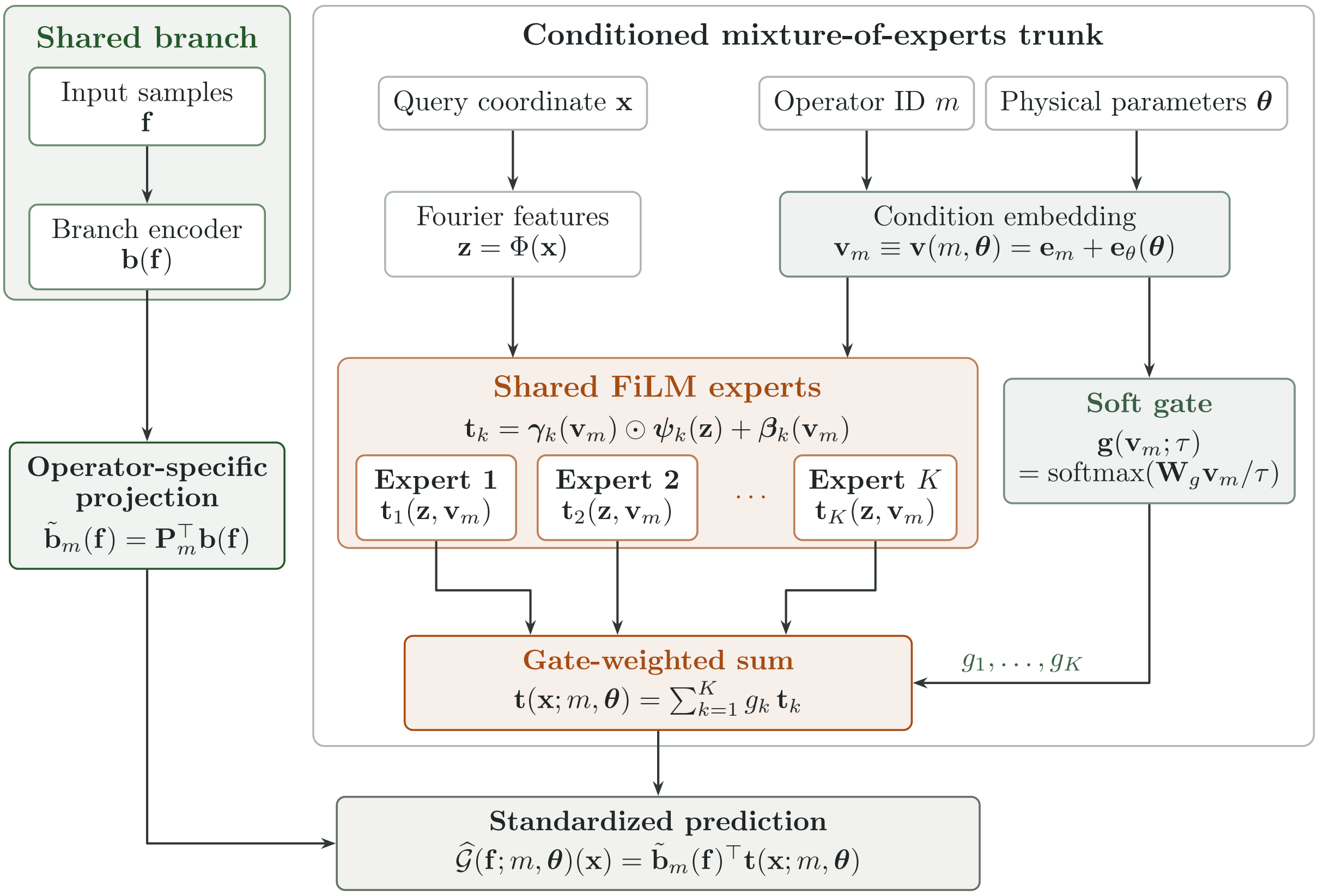

MODNO shares its input branch across operators and learns a separate set of trunk basis functions for each operator (Eq.~\eqref{eq:separate_trunks}).
The shared FiLM baseline uses one trunk and scales and shifts its output features according to the operator and its physical parameters.
MoE-DeepMONet constructs each operator's basis from a shared bank of trunk experts.
Compared with a standard DeepONet, it adds four components:
(i) the trunk is a mixture of $K$ experts that are shared by all operators;
(ii) each expert is modulated by FiLM according to the operator and its physical parameters;
(iii) the mixing weights are computed by a gating network from the same operator information; and
(iv) an operator-specific projection couples the shared branch with the trunk.
Components (i)--(iii) allow each operator to build its own basis from a common pool of functions, and component (iv) allows each operator to use the shared branch coefficients in its own way.
Table~\ref{tab:model_comparison} compares these components with related DeepONet-type models, and Fig.~\ref{fig:architecture} shows the architecture.

\begin{table}[!htbp]
\footnotesize
\centering
\caption{Comparison of DeepONet-type architectures. $M$: number of operators; $K$: number of experts; $\mathbf x$: query coordinate; $(m,\boldsymbol\theta)$: operator index and physical parameters. \meetingrev{ODE stands for ordinary differential equation.}}
\label{tab:model_comparison}
\renewcommand{\arraystretch}{1.25}
\begin{tabular}{l c c c c}
\toprule
Model & Branches & Trunks & \makecell{Mixing weights\\depend on} & \makecell{Operator-specific\\coupling} \\
\midrule
Single-operator DeepONets~\cite{lu2021deeponet} & $M$ & $M$ & -- & separate networks \\
MODNO~\cite{zhang2024modno} & 1 & $M$ & -- & separate trunks \\
\makecell[l]{Shared FiLM DeepONet\\(ODE baseline)} & 1 & 1 (FiLM on $(m,\boldsymbol\theta)$) & -- & \makecell{learned projection\\$\mathbf P_m$} \\
PoU-MoE DeepONet~\cite{sharma2025ensemble} & 1 & $K$ & \makecell{$\mathbf x$ (spatial\\partition of unity)} & -- \\
MoE-DeepMONet (ours) & 1 & $K$ (FiLM on $(m,\boldsymbol\theta)$) & $(m,\boldsymbol\theta)$ & projection $\mathbf P_m$ \\
\bottomrule
\end{tabular}
\end{table}

For one sample, the forward pass consists of five steps, which are detailed in Section~\ref{sec:architecture}:
(1) the branch maps the sensor values $\mathbf f$ to coefficients $\mathbf b(\mathbf f)\in\mathbb R^p$;
(2) the operator index and the physical parameters are combined into a conditioning vector $\meetingrev{\mathbf v_m\equiv\mathbf v(m,\boldsymbol\theta)}\in\mathbb R^{d_e}$;
(3) each expert evaluates $p$ features at the query point, and FiLM rescales and shifts them according to $\meetingrev{\mathbf v_m}$;
(4) the gating network turns $\meetingrev{\mathbf v_m}$ into $K$ nonnegative weights that sum to one, and the expert features are averaged with these weights; and
(5) the branch coefficients, re-mapped by $\mathbf P_m$, are paired with the mixed trunk features.
The branch coefficients, condition vector, and gate weights are computed once per sample. At each query point, the expert features are combined using these same weights and paired with the projected branch coefficients to produce the prediction.
Table~\ref{tab:notation} lists the quantities involved and their dimensions.
Section~\ref{sec:basis} then analyzes which functions the model can represent, and Sections~\ref{sec:training} and~\ref{sec:cqr} describe training and conformal calibration.

\begin{table}[!htbp]
\footnotesize
\centering
\caption{Main quantities of MoE-DeepMONet for one sample of operator $m$.}
\label{tab:notation}
\renewcommand{\arraystretch}{1.2}
\begin{tabular}{l l l}
\toprule
Symbol & Meaning & Dimension \\
\midrule
$\mathbf f$ & input function at $N_s$ sensors & $\mathbb R^{N_s}$ \\
$\mathbf b(\mathbf f)$ & \meetingrev{shared branch coefficients from the input function} & $\mathbb R^{p}$ \\
$\mathbf z=\Phi(\mathbf x)$ & Fourier features of the query point $\mathbf x\in\mathbb R^{d_x}$ & $\mathbb R^{d_z}$ \\
$\mathbf e_m$, $\mathbf e_\theta(\boldsymbol\theta)$ & operator embedding and parameter embedding & $\mathbb R^{d_e}$ \\
$\meetingrev{\mathbf v_m}=\mathbf e_m+\mathbf e_\theta(\boldsymbol\theta)$ & conditioning vector & $\mathbb R^{d_e}$ \\
$\boldsymbol\psi_k(\mathbf z)$ & core features of expert $k=1,\ldots,K$ (shared by all operators) & $\mathbb R^{p}$ \\
$\boldsymbol\gamma_k(\meetingrev{\mathbf v_m})$, $\boldsymbol\beta_k(\meetingrev{\mathbf v_m})$ & FiLM scale and shift of expert $k$ & $\mathbb R^{p}$ \\
$\mathbf t_k(\mathbf z,\meetingrev{\mathbf v_m})$ & modulated features of expert $k$ & $\mathbb R^{p}$ \\
$\mathbf g(\meetingrev{\mathbf v_m};\tau)$ & gating weights, temperature $\tau$ & $\Delta^{K-1}\subset\mathbb R^{K}$ \\
$\mathbf t(\mathbf x;m,\boldsymbol\theta)$ & mixture-of-experts trunk & $\mathbb R^{p}$ \\
$\mathbf P_m$ & operator-specific projection & $\mathbb R^{p\times p}$ \\
\meetingrev{$\tilde{\mathbf b}_m(\mathbf f)=\mathbf P_m^\top\mathbf b(\mathbf f)$} & \meetingrev{projected branch coefficients} & \meetingrev{$\mathbb R^p$} \\
\bottomrule
\end{tabular}
\end{table}

\subsection{Architecture}
\label{sec:architecture}

We first construct the information that drives the conditioning, since the trunk must know which operator it represents and at which physical parameters.
The operator index is encoded by a learned embedding $\mathbf e_m\in\mathbb R^{d_e}$, i.e., the $m$-th row of a trainable $M\times d_e$ table, and the (zero-padded) physical parameters by a multilayer perceptron (MLP) $\mathbf e_\theta:\mathbb R^{d_\theta}\to\mathbb R^{d_e}$.
Their sum defines the conditioning vector
\begin{equation}
  \meetingrev{\mathbf v_m}\equiv\mathbf v(m,\boldsymbol\theta)=\mathbf e_m+\mathbf e_\theta(\boldsymbol\theta)\in\mathbb R^{d_e}.
  \label{eq:conditioning}
\end{equation}
The two parts play different roles.
The discrete part $\mathbf e_m$ distinguishes governing equations, and the continuous part $\mathbf e_\theta(\boldsymbol\theta)$ lets the trunk change smoothly with the physical parameters within one operator.
The embedding $\mathbf e_m$ also tells the network how to read the padded parameter vector, because the same entry of $\boldsymbol\theta$ can hold, for example, a diffusivity for one operator and a wave speed for another.
All layers that receive $\meetingrev{\mathbf v_m}$ below (FiLM and gate) start with an affine map $\mathbf W\meetingrev{\mathbf v_m}+\mathbf h$, and
\begin{equation}
  \mathbf W\meetingrev{\mathbf v_m}+\mathbf h=\mathbf W\mathbf e_\theta(\boldsymbol\theta)+\bigl(\mathbf h+\mathbf W\mathbf e_m\bigr),
  \label{eq:embedding_bias}
\end{equation}
so the operator embedding acts as an operator-specific bias of every conditioned layer, while the parameter embedding provides the parameter-dependent part.
The query point enters only through the Fourier features $\mathbf z=\Phi(\mathbf x)$ of Eq.~\eqref{eq:fourier_features}.
Keeping $\mathbf z$ and $\meetingrev{\mathbf v_m}$ in separate pathways ensures that the trunk features depend on space through $\mathbf z$ and on the operator only through the modulation and the mixing defined next.

The conditioning vector acts on a bank of $K$ trunk experts.
Each expert $k=1,\ldots,K$ has a core MLP $\boldsymbol\psi_k:\mathbb R^{d_z}\to\mathbb R^{p}$ that depends only on the query point, so its $p$ outputs $\psi_{k1}(\mathbf z),\ldots,\psi_{kp}(\mathbf z)$ can be viewed as $p$ basis functions in the sense of Eq.~\eqref{eq:deeponet}.
Altogether the experts provide a pool of $Kp$ basis functions that every operator can use.
If the experts were only averaged, each operator could weight a whole expert but not its individual basis functions.
To allow finer, operator-dependent changes, each expert is modulated by feature-wise linear modulation (FiLM)~\cite{perez2018film,dumoulin2017conditional},
\begin{equation}
  \mathbf t_k(\mathbf z,\meetingrev{\mathbf v_m})=\boldsymbol\gamma_k(\meetingrev{\mathbf v_m})\odot\boldsymbol\psi_k(\mathbf z)+\boldsymbol\beta_k(\meetingrev{\mathbf v_m})\in\mathbb R^{p},
  \qquad
  \boldsymbol\gamma_k(\meetingrev{\mathbf v_m})=\sigma_\gamma\bigl(\mathbf W_k^{\gamma}\meetingrev{\mathbf v_m}+\mathbf h_k^{\gamma}\bigr),
  \quad
  \boldsymbol\beta_k(\meetingrev{\mathbf v_m})=\mathbf W_k^{\beta}\meetingrev{\mathbf v_m}+\mathbf h_k^{\beta},
  \label{eq:film_expert}
\end{equation}
where $\odot$ is the elementwise product, and $\mathbf W_k^{\gamma},\mathbf W_k^{\beta}\in\mathbb R^{p\times d_e}$ and $\mathbf h_k^{\gamma},\mathbf h_k^{\beta}\in\mathbb R^{p}$ are trainable.
Written componentwise, the $\ell$-th feature of expert $k$ is $t_{k\ell}=\gamma_{k\ell}(\meetingrev{\mathbf v_m})\,\psi_{k\ell}(\mathbf z)+\beta_{k\ell}(\meetingrev{\mathbf v_m})$.
The scale $\gamma_{k\ell}$ changes the amplitude of one basis function; it can also reverse its sign or switch it off ($\gamma_{k\ell}=0$).
The shift $\beta_{k\ell}$ does not depend on $\mathbf x$, so it adds a constant function to the basis function.
Since both depend on $\meetingrev{\mathbf v_m}$, the same core basis can be used with different amplitudes for different operators and parameter values; for example, a basis function that represents a fine spatial scale can be damped for an operator with strong diffusion and retained for pure transport.
The PDE experiments use the identity for $\sigma_\gamma$, giving an affine FiLM layer. \meetingrev{The five-operator benchmark uses} $\tanh$, which restricts each multiplicative coefficient $\gamma_{k\ell}$ to $(-1,1)$.
\meetingrev{All operators share the expert cores and FiLM maps. For a given expert, the scale and shift vary with $\mathbf v_m$.}

FiLM determines the form of each expert's features; how much each expert contributes is decided separately by gating weights obtained from the same conditioning vector,
\begin{equation}
  \mathbf g(\meetingrev{\mathbf v_m};\tau)=\operatorname{softmax}\!\left(\frac{\mathbf W_g\meetingrev{\mathbf v_m}}{\tau}\right)\in\Delta^{K-1},
  \qquad
  g_k(\meetingrev{\mathbf v_m};\tau)=\frac{\exp\bigl(\mathbf w_{g,k}^{\top}\meetingrev{\mathbf v_m}/\tau\bigr)}{\sum_{k'=1}^{K}\exp\bigl(\mathbf w_{g,k'}^{\top}\meetingrev{\mathbf v_m}/\tau\bigr)},
  \label{eq:gate}
\end{equation}
where \meetingrev{the shared gate matrix $\mathbf W_g\in\mathbb R^{K\times d_e}$} has rows $\mathbf w_{g,k}^{\top}$, $\Delta^{K-1}=\{\mathbf g\in\mathbb R^K: g_k\ge0,\ \sum_kg_k=1\}$ is the probability simplex, and $\tau>0$ is a temperature.
The mixture-of-experts trunk is the weighted average of the modulated experts,
\begin{equation}
  \mathbf t(\mathbf x;m,\boldsymbol\theta)=\sum_{k=1}^{K}g_k(\meetingrev{\mathbf v_m};\tau)\,\mathbf t_k(\mathbf z,\meetingrev{\mathbf v_m}),
  \qquad \mathbf z=\Phi(\mathbf x),\quad \meetingrev{\mathbf v_m}=\mathbf v(m,\boldsymbol\theta).
  \label{eq:moe_trunk}
\end{equation}
Three properties of the gate are important.
First, because the weights are nonnegative and sum to one, $\mathbf t$ is a convex combination of the expert features and stays on their scale for any $K$; the weights also compete, so that increasing the contribution of one expert decreases the others.
Second, the temperature controls how selective the gate is. For large $\tau$, the weights approach $1/K$. As $\tau\to0^+$, the weight of the expert with the largest logit approaches one when that logit is unique.
When $\tau$ is decreased during training, as in the ODE experiments, all experts receive gradients in the early epochs and the mixtures become more selective later.
Third, unlike spatial MoE models~\cite{sharma2025ensemble,hao2023gnot}, the gate depends neither on $\mathbf x$ nor on the input function.
All query points of a sample therefore share the same weights, and the gate selects a combination of basis functions for the operator and its parameters rather than a region of the domain.
This matches the setting of this work, in which the operators differ by their governing equation over the whole domain, and it also means that the gate is evaluated once per sample instead of once per query point.
The gate logits are linear in $\meetingrev{\mathbf v_m}$. The parameter encoder and the softmax allow the weights to depend nonlinearly on $\boldsymbol\theta$. A deeper gate did not improve accuracy in our ablation study (\meetingrev{Table~\ref{tab:ode_core_ablation}}).

The mixture in Eq.~\eqref{eq:moe_trunk} adapts the trunk to the operator, but the coupling between branch and trunk is still fixed: in Eq.~\eqref{eq:conditioned_trunk}, the $\ell$-th branch coefficient always multiplies the $\ell$-th trunk feature.
Because the branch is shared, the same input function produces the same coefficient vector $\mathbf b(\mathbf f)$ for every operator, although the operators transform the input in different ways.
The following idealized example shows why an operator-specific linear map between the two is natural.
Consider the advection--diffusion equation $u_t=\nu\Delta u-\mathbf a\cdot\nabla u$ on the periodic unit square and expand the initial field in real Fourier modes, $u_0(\mathbf x)=\sum_{\mathbf n}\bigl(c^{\mathrm c}_{\mathbf n}\cos(\mathbf k_{\mathbf n}\cdot\mathbf x)+c^{\mathrm s}_{\mathbf n}\sin(\mathbf k_{\mathbf n}\cdot\mathbf x)\bigr)$ with $\mathbf k_{\mathbf n}=2\pi\mathbf n$.
Each mode is damped by diffusion and shifted by advection, $\cos(\mathbf k_{\mathbf n}\cdot\mathbf x)\mapsto e^{-\nu\|\mathbf k_{\mathbf n}\|^2t_f}\cos(\mathbf k_{\mathbf n}\cdot\mathbf x-\omega_{\mathbf n})$ with phase $\omega_{\mathbf n}=\mathbf a\cdot\mathbf k_{\mathbf n}t_f$, and similarly for the sine.
Expanding $\cos(\mathbf k\cdot\mathbf x-\omega)$ and $\sin(\mathbf k\cdot\mathbf x-\omega)$ gives
\begin{equation}
  u(\mathbf x,t_f)=\mathbf c^{\top}\boldsymbol\Lambda\,\boldsymbol\phi(\mathbf x),
  \qquad
  \boldsymbol\Lambda=\operatorname{blockdiag}_{\mathbf n}\Bigl(e^{-\nu\|\mathbf k_{\mathbf n}\|^2t_f}\,\mathbf R(\omega_{\mathbf n})^{\top}\Bigr),
  \qquad
  \mathbf R(\omega)=\begin{pmatrix}\cos\omega&-\sin\omega\\ \sin\omega&\cos\omega\end{pmatrix},
  \label{eq:fourier_example}
\end{equation}
where $\mathbf c$ stacks the pairs $(c^{\mathrm c}_{\mathbf n},c^{\mathrm s}_{\mathbf n})$ and $\boldsymbol\phi(\mathbf x)$ stacks the pairs $(\cos(\mathbf k_{\mathbf n}\cdot\mathbf x),\sin(\mathbf k_{\mathbf n}\cdot\mathbf x))$.
Equation~\eqref{eq:fourier_example} has the DeepONet form $\mathbf b^{\top}\boldsymbol\Lambda\,\mathbf t$ with branch $\mathbf b=\mathbf c$ (which depends only on $u_0$), trunk $\mathbf t=\boldsymbol\phi$ (which depends only on $\mathbf x$), and an operator-dependent matrix $\boldsymbol\Lambda$ between them.
For pure diffusion ($\mathbf a=\mathbf 0$), $\boldsymbol\Lambda$ is diagonal, and a rescaling of each basis function, as provided by FiLM, suffices.
For advection, $\boldsymbol\Lambda$ rotates each cosine--sine pair and thus couples different latent components, which no elementwise modulation can do.
The learned features are of course not Fourier modes, but the example suggests that a shared branch should be complemented by an operator-specific linear map.
We therefore insert a projection matrix $\mathbf P_m\in\mathbb R^{p\times p}$ for each operator and define the prediction
\begin{equation}
  \widehat{\mathcal G}(\mathbf f;m,\boldsymbol\theta)(\mathbf x)
  =\bigl(\mathbf P_m^{\top}\mathbf b(\mathbf f)\bigr)^{\top}\mathbf t(\mathbf x;m,\boldsymbol\theta)
  =\mathbf b(\mathbf f)^{\top}\mathbf P_m\,\mathbf t(\mathbf x;m,\boldsymbol\theta).
  \label{eq:prediction}
\end{equation}
The two forms of Eq.~\eqref{eq:prediction} give two equivalent readings: $\mathbf P_m$ re-maps the shared coefficients into operator-specific coefficients $\mathbf P_m^{\top}\mathbf b(\mathbf f)$, or it defines an operator-specific bilinear form between branch and trunk features, which plays the role of $\boldsymbol\Lambda$ in Eq.~\eqref{eq:fourier_example}.
The dependence on the physical parameters, such as the values of $\nu$ and $\mathbf a$ in $\boldsymbol\Lambda$, is left to the trunk, which receives $\boldsymbol\theta$ through FiLM and the gate.
Each $\mathbf P_m$ is initialized as the identity, so that training starts from the conditioned-trunk model~\eqref{eq:conditioned_trunk} and learns the operator-specific coupling as a deviation from it.
Finally, the network predicts on a normalized scale; with the training mean $\bar y$ and standard deviation $s_y$ of the outputs, the prediction in physical units is $\bar y+s_y\,\widehat{\mathcal G}$.
In the PDE experiments, $\bar y$ and $s_y$ are pooled over the operators of a group (Section~\ref{sec:setup}).

\subsection{Structure of the learned basis}
\label{sec:basis}

We now insert Eqs.~\eqref{eq:film_expert} and \eqref{eq:moe_trunk} into Eq.~\eqref{eq:prediction} to see which functions the model can represent and how it differs from the reference models.
Let $\tilde{\mathbf b}_m(\mathbf f)=\mathbf P_m^{\top}\mathbf b(\mathbf f)$ denote the projected branch coefficients.
For the $\ell$-th trunk feature, substituting $t_{k\ell}=\gamma_{k\ell}\psi_{k\ell}+\beta_{k\ell}$ into the mixture and collecting the terms that do not depend on $\mathbf x$ gives
\begin{equation}
  t_\ell(\mathbf x;m,\boldsymbol\theta)
  =\sum_{k=1}^{K}g_k(\meetingrev{\mathbf v_m})\bigl[\gamma_{k\ell}(\meetingrev{\mathbf v_m})\,\psi_{k\ell}(\mathbf z)+\beta_{k\ell}(\meetingrev{\mathbf v_m})\bigr]
  =\sum_{k=1}^{K}\eta_{k\ell}(\meetingrev{\mathbf v_m})\,\psi_{k\ell}(\mathbf z)+\bar\beta_\ell(\meetingrev{\mathbf v_m}),
  \label{eq:effective_feature}
\end{equation}
with $\eta_{k\ell}(\meetingrev{\mathbf v_m})=g_k(\meetingrev{\mathbf v_m})\gamma_{k\ell}(\meetingrev{\mathbf v_m})$ and $\bar\beta_\ell(\meetingrev{\mathbf v_m})=\sum_{k}g_k(\meetingrev{\mathbf v_m})\beta_{k\ell}(\meetingrev{\mathbf v_m})$.
Each trunk feature is thus a linear combination of the $K$ core functions $\psi_{1\ell},\ldots,\psi_{K\ell}$ and of the constant function, with coefficients that depend only on the operator and its parameters.
Multiplying by the coefficients $\tilde b_{m,\ell}(\mathbf f)$ and summing over $\ell$ yields
\begin{equation}
  \widehat{\mathcal G}(\mathbf f;m,\boldsymbol\theta)(\mathbf x)
  =\sum_{k=1}^{K}\sum_{\ell=1}^{p}
  \underbrace{\tilde b_{m,\ell}(\mathbf f)}_{\text{input, operator}}\,
  \underbrace{\eta_{k\ell}(\meetingrev{\mathbf v_m})}_{\text{operator, parameters}}\,
  \underbrace{\psi_{k\ell}(\mathbf z)}_{\text{shared basis}}
  \;+\;\underbrace{\tilde{\mathbf b}_m(\mathbf f)^{\top}\bar{\boldsymbol\beta}(\meetingrev{\mathbf v_m})}_{\text{constant in }\mathbf x} .
  \label{eq:expanded_prediction}
\end{equation}
Equation~\eqref{eq:expanded_prediction} is a DeepONet expansion over a dictionary of $Kp$ shared basis functions $\psi_{k\ell}$, in which the coefficient of each basis function is the product of two terms. The first depends on the input function and the projection for operator $m$. The second depends on the operator and its physical parameters.

The expansion makes the difference to a single conditioned trunk precise.
For a fixed operator and fixed parameters, Eq.~\eqref{eq:prediction} is linear in the coefficients, so every prediction lies in the trunk space
\begin{equation}
  \mathcal T_{m,\boldsymbol\theta}=\operatorname{span}\bigl\{t_1(\cdot;m,\boldsymbol\theta),\ldots,t_p(\cdot;m,\boldsymbol\theta)\bigr\}
  \ \subset\ \mathcal S_K=\operatorname{span}\bigl(\{\psi_{k\ell}\}_{k\le K,\,\ell\le p}\cup\{1\}\bigr),
  \label{eq:trunk_space}
\end{equation}
whose dimension is at most $p$, while the ambient space $\mathcal S_K$ has dimension up to $Kp+1$.
With a single FiLM-conditioned trunk ($K=1$), each trunk feature is a scaled and shifted version of one shared core feature. With $K>1$, each trunk feature can combine the corresponding core features from all $K$ experts. The coefficients of this combination and its constant shift depend on $m$ and $\boldsymbol\theta$. For fixed $m$, the resulting trunk features vary continuously with $\boldsymbol\theta$. A single trunk widened to $Kp$ features has the same upper bound of $Kp+1$ on the ambient dimension. \meetingrev{Table~\ref{tab:ode_main}} compares the single-trunk and multi-expert configurations at similar total parameter counts on the five-operator benchmark.
The expansion also clarifies why FiLM is applied to each expert before mixing.
Applying FiLM after mixing gives $\eta_{k\ell}=g_k\gamma_\ell$, with the same feature scale $\gamma_\ell$ for every expert. Applying FiLM before mixing gives expert- and feature-specific coefficients $\eta_{k\ell}=g_k\gamma_{k\ell}$.

\begin{remark}[Special cases]
\label{rem:special_cases}
We relate MoE-DeepMONet to the two reference architectures in Section~\ref{sec:multi_operator}.
(a) For $K=1$ and $\mathbf P_m=\mathbf I$, Eq.~\eqref{eq:prediction} reduces to a FiLM-conditioned DeepONet of the form~\eqref{eq:conditioned_trunk}.
(b) Let $K=M$, $\boldsymbol\gamma_k\equiv c\mathbf 1$ with $0<c<1$, $\boldsymbol\beta_k\equiv\mathbf 0$, and $\mathbf P_m=\mathbf I$. If $\mathbf w_{g,m}^{\top}\mathbf v(m,\boldsymbol\theta)>\mathbf w_{g,k}^{\top}\mathbf v(m,\boldsymbol\theta)$ for all $k\neq m$, then $g_k\to\delta_{km}$ as $\tau\to0^+$. The limiting prediction is $\mathbf b(\mathbf f)^\top[c\,\boldsymbol\psi_m(\mathbf z)]$, which has the separate-trunk form of Eq.~\eqref{eq:separate_trunks} with a shared branch independent of $\boldsymbol\theta$.
\end{remark}

The same structure determines how the number of parameters grows with the number of operators.
Let $n_b$ and $n_\psi$ denote the number of parameters of the branch network and of one expert core, and let $n_\theta$ be the number of parameters of the parameter encoder $\mathbf e_\theta$.
Each expert additionally has two FiLM maps with $p(d_e+1)$ parameters each and one row of $\mathbf W_g$ with $d_e$ parameters, and each operator has one embedding with $d_e$ parameters and one projection with $p^2$ parameters.
In total,
\begin{equation}
  n_{\mathrm{MoE}}=\underbrace{n_b+n_\theta}_{\text{shared}}+\underbrace{K\bigl(n_\psi+2p(d_e+1)+d_e\bigr)}_{\text{experts, FiLM, gate}}+\underbrace{M\bigl(p^2+d_e\bigr)}_{\text{per operator}},
  \qquad
  n_{\mathrm{sep}}=n_b+Mn_\psi ,
  \label{eq:param_count}
\end{equation}
where $n_{\mathrm{sep}}$ refers to the separate-trunk model~\eqref{eq:separate_trunks}.
The number of experts $K$ is a design choice that does not have to grow with $M$; the cost of an additional operator is therefore $p^2+d_e$ parameters in MoE-DeepMONet, compared with a full trunk of $n_\psi$ parameters in the separate-trunk model and a full DeepONet of $n_b+n_\psi$ parameters when separate networks are trained.
In the PDE models of Section~\ref{sec:experiments}, for example, $p^2+d_e=4{,}112$, whereas one trunk with two hidden layers of width 128 has $n_\psi=29{,}248$ parameters and the convolutional branch has more than $1.5$ million.
The price of sharing is computational: every query point is evaluated by all $K$ experts, so the trunk is about $K$ times as expensive as a single trunk of the same width.

\subsection{Training}
\label{sec:training}

The operators are trained jointly, with each operator contributing the same number of samples per epoch.
In each PDE group, the training samples from all operators are pooled and shuffled before batching.
Each sample provides $N_q$ query points.
Writing $\hat y_{ij}$ and $y_{ij}$ for the normalized prediction and target of sample $i$ at query $j$, the training loss is
\begin{equation}
  \mathcal L=\underbrace{\frac{1}{|\mathcal B|N_q}\sum_{i\in\mathcal B}\sum_{j=1}^{N_q}\bigl(\hat y_{ij}-y_{ij}\bigr)^2}_{\mathcal L_{\mathrm{MSE}}}
  \;+\;\lambda_{\nabla}\,\mathcal L_{\nabla}\;+\;\lambda_{\mathrm{LB}}\,\mathcal L_{\mathrm{LB}} .
  \label{eq:loss}
\end{equation}
The first term is the field-value mean squared error of Eq.~\eqref{eq:deeponet_loss}, computed on standardized outputs.

The second term controls the spatial derivatives of the prediction.
The MSE only compares values at isolated query points and does not penalize a prediction that has the right values but the wrong slopes between them.
For each PDE sample, we draw $N_{\mathrm{base}}=256$ base points without replacement from grid locations where both forward neighbors lie within the grid. For a base point $\mathbf x_j$, these neighbors are $\mathbf x_j^{(1)}=\mathbf x_j+(h,0)$ and $\mathbf x_j^{(2)}=\mathbf x_j+(0,h)$, where $h$ is the grid spacing. Together these give $N_q=3N_{\mathrm{base}}=768$ query entries for the field loss. The spatial loss is the sum of the mean squared errors of the predicted differences in the two coordinate directions,
\begin{equation}
  \mathcal L_{\nabla}=\sum_{d=1}^{2}\frac{1}{|\mathcal B|N_{\mathrm{base}}}\sum_{i\in\mathcal B}\sum_{j=1}^{N_{\mathrm{base}}}
  \Bigl(\bigl(\hat y_{i}(\mathbf x_j^{(d)})-\hat y_{i}(\mathbf x_j)\bigr)-\bigl(y_{i}(\mathbf x_j^{(d)})-y_{i}(\mathbf x_j)\bigr)\Bigr)^2 .
  \label{eq:grad_loss}
\end{equation}
Up to the factor $h^2$, $\mathcal L_{\nabla}$ is the mean squared error of the first-order finite-difference approximation of $\nabla u$, i.e., a discrete $H^1$-seminorm penalty, and it requires only the two additional query points per sampled point.

The third term is the load-balancing loss commonly used in MoE models~\cite{shazeer2017moe}.
Without it, the gate can collapse onto one expert early in training, after which the other experts receive almost no gradient and remain unused.
Since the gate is constant over the query points of a sample, the average weight of expert $k$ is computed once per sample,
\begin{equation}
  \langle g_k\rangle_{\mathcal B}=\frac{1}{|\mathcal B|}\sum_{i\in\mathcal B}g_k\bigl(\mathbf v(m_i,\boldsymbol\theta_i);\tau\bigr),
  \qquad
  \mathcal L_{\mathrm{LB}}=K\sum_{k=1}^{K}\Bigl(\langle g_k\rangle_{\mathcal B}-\frac1K\Bigr)^2 .
  \label{eq:load_balance}
\end{equation}
$\mathcal L_{\mathrm{LB}}$ vanishes when every expert receives the average weight $1/K$ over the batch and reaches its maximum $K-1$ when all samples use the same expert.
The penalty acts on the batch average and not on individual samples: it allows each operator to concentrate on a few experts as long as different operators use different ones.
When we use the load-balancing term, we give it a small coefficient to encourage similar batch-averaged gate weights across experts (\ref{app:implementation}\meetingrev{ and Table~\ref{tab:ode_core_ablation}}).
All parameters are optimized with Adam~\cite{kingma2015adam}, and the checkpoint with the lowest validation error averaged over the operators is retained.
Algorithm~\ref{alg:training} summarizes the procedure.

\begin{algorithm}[!htbp]
\caption{Training of MoE-DeepMONet}
\label{alg:training}
\begin{algorithmic}[1]
\small
\Require Training and validation data of operators $m=1,\ldots,M$; number of experts $K$; temperature schedule $\tau$; loss weights $\lambda_\nabla,\lambda_{\mathrm{LB}}$
\State Compute normalization statistics from the training data
\State Sample the Fourier frequencies $\boldsymbol\Omega$ once and keep them fixed; initialize $\mathbf P_m=\mathbf I$ for all $m$
\For{each epoch}
  \State Set the learning rate and the temperature $\tau$ according to their schedules
  \For{each training mini-batch $\mathcal B$}
    \State Compute $\mathbf b(\mathbf f_i)$ and $\mathbf v_i=\meetingrev{\mathbf v(m_i,\boldsymbol\theta_i)}$ for every sample $i\in\mathcal B$
    \State Compute one gate vector $\mathbf g(\mathbf v_i;\tau)$ per sample by Eq.~\eqref{eq:gate}
    \State Evaluate the expert features $\mathbf t_k(\Phi(\mathbf x_{ij}),\mathbf v_i)$ at all queries by Eq.~\eqref{eq:film_expert} and mix them by Eq.~\eqref{eq:moe_trunk}
    \State Predict $\hat y_{ij}=\mathbf b(\mathbf f_i)^{\top}\mathbf P_{m_i}\mathbf t(\mathbf x_{ij};m_i,\boldsymbol\theta_i)$
    \State Update all trainable parameters with one Adam step on $\mathcal L$ in Eq.~\eqref{eq:loss}
  \EndFor
  \State At scheduled validation epochs, evaluate the validation error averaged over operators and retain the best checkpoint
\EndFor
\State \Return selected parameters and normalization statistics
\end{algorithmic}
\end{algorithm}

\subsection{Uncertainty quantification with conformalized quantile regression}
\label{sec:cqr}

A point prediction gives no indication of how far it may be from the true solution for a new input.
We construct prediction intervals with conformalized quantile regression (CQR)~\cite{romano2019cqr}, which has been applied to DeepONet in~\cite{moya2024conformalized,mollaali2024voltage}.
CQR proceeds in two steps.
A quantile model first learns where the lower and upper tails of the output distribution lie, which gives intervals whose width adapts to the input and the query point but whose coverage is not guaranteed.
Calibration then adjusts the interval endpoints using held-out samples. When the calibration samples and a new sample from the same operator are exchangeable, the calibrated interval has marginal coverage of at least the nominal level at each fixed query coordinate.

The quantile model is a separate MoE-DeepMONet with two outputs.
For a miscoverage level $\alpha\in(0,1)$, for example $\alpha=0.05$ for 95\% intervals, the two outputs estimate the $\alpha/2$ and $1-\alpha/2$ quantiles of the solution value.
The two outputs share the branch, experts, and gate. Each operator has two projection matrices $\mathbf P_m^{\mathrm{lo}}$ and $\mathbf P_m^{\mathrm{hi}}$ in place of $\mathbf P_m$. In the PDE models, each of the two output heads also has a learned scalar bias for each operator.
Quantiles are learned with the pinball loss $\ell_q(r)=\max\{qr,(q-1)r\}$ of a residual $r$ at quantile level $q$.
This loss penalizes underestimation with weight $q$ and overestimation with weight $1-q$; its expected value is minimized by the $q$-quantile of the target distribution, so for $q=0.025$ the prediction is pushed below most observations and for $q=0.975$ above most of them.
At each query point, we sort the two outputs to obtain the lower and upper quantile estimates $\hat q^{\mathrm{lo}}_{m}(\mathbf f,\boldsymbol\theta;\mathbf x)\le\hat q^{\mathrm{hi}}_{m}(\mathbf f,\boldsymbol\theta;\mathbf x)$. Averaging the two pinball losses over samples and query points gives
\begin{equation}
  \mathcal L_{\mathrm Q}=\frac{1}{2|\mathcal B|N_q}\sum_{i\in\mathcal B}\sum_{j=1}^{N_q}
  \Bigl[\ell_{\alpha/2}\bigl(y_{ij}-\hat q^{\mathrm{lo}}_{ij}\bigr)+\ell_{1-\alpha/2}\bigl(y_{ij}-\hat q^{\mathrm{hi}}_{ij}\bigr)\Bigr].
  \label{eq:pinball}
\end{equation}
The training objective is $\mathcal L_{\mathrm Q}$ for the ODE benchmark and $\mathcal L_{\mathrm Q}+0.01\mathcal L_{\mathrm{LB}}$ for the PDE experiments.

In the calibration step, the trained quantile model is frozen and applied to $n_{\mathrm{cal}}$ calibration samples of operator $m$ that were used neither for training nor for validation.
For each query point $\mathbf x_j$ on a fixed evaluation grid, we compute the conformity scores~\cite{romano2019cqr}
\begin{equation}
  E_{i,j}=\max\Bigl\{\hat q^{\mathrm{lo}}_{m}(\mathbf f_i,\boldsymbol\theta_i;\mathbf x_j)-y_{i}(\mathbf x_j),\ \ y_{i}(\mathbf x_j)-\hat q^{\mathrm{hi}}_{m}(\mathbf f_i,\boldsymbol\theta_i;\mathbf x_j)\Bigr\},
  \qquad i=1,\ldots,n_{\mathrm{cal}}.
  \label{eq:conformity}
\end{equation}
For a value outside the uncalibrated interval, $E_{i,j}$ is its distance to the nearer endpoint. The score is zero at either endpoint and equals minus the distance to the nearer endpoint in the strict interior.
Let $k=\lceil(n_{\mathrm{cal}}+1)(1-\alpha)\rceil$. If $k\le n_{\mathrm{cal}}$, let $\hat Q_{m,j}$ be the $k$-th smallest calibration score for operator $m$ at $\mathbf x_j$. If $k=n_{\mathrm{cal}}+1$, set $\hat Q_{m,j}=+\infty$. With $n_{\mathrm{cal}}=200$ and $\alpha=0.05$, $k=191$. Applying this correction to the endpoints gives the prediction interval for a new input,
\begin{equation}
  C_{m}(\mathbf f,\boldsymbol\theta;\mathbf x_j)=\Bigl[\hat q^{\mathrm{lo}}_{m}(\mathbf f,\boldsymbol\theta;\mathbf x_j)-\hat Q_{m,j},\ \ \hat q^{\mathrm{hi}}_{m}(\mathbf f,\boldsymbol\theta;\mathbf x_j)+\hat Q_{m,j}\Bigr].
  \label{eq:cqr_interval}
\end{equation}
By construction, $y_i(\mathbf x_j)\in C_m(\mathbf f_i,\boldsymbol\theta_i;\mathbf x_j)$ exactly when $E_{i,j}\le\hat Q_{m,j}$, so the calibrated interval contains the true value for at least a fraction $1-\alpha$ of the calibration samples.
A positive calibration correction widens the interval, and a negative correction narrows it.
Suppose the calibration samples and the new sample for operator $m$ are exchangeable. When there are no ties, the test score has a uniform rank among the $n_{\mathrm{cal}}+1$ scores. Even when scores are tied, the calibrated interval satisfies~\cite{romano2019cqr}
\begin{equation}
  \mathbb P\Bigl\{y(\mathbf x_j)\in C_{m}(\mathbf f,\boldsymbol\theta;\mathbf x_j)\Bigr\}\ \ge\ 1-\alpha
  \label{eq:coverage_guarantee}
\end{equation}
for every fixed query point $\mathbf x_j$, where the probability is taken over the calibration set and the test sample.
If the scores have no ties, the coverage is also bounded above by $1-\alpha+1/(n_{\mathrm{cal}}+1)$, so the intervals are not unnecessarily conservative.

Two design choices follow from the multi-operator setting.
The calibration is performed separately for each operator and each query point, because the prediction error differs between operators (for example, between diffusion and transport) and across the domain; a single correction for all operators would widen the intervals of the accurate operators to compensate for the least accurate one.
The calibration unit is a complete sample (one field), so the values at different query points of the same field, which are strongly correlated, are not treated as independent observations.
The guarantee~\eqref{eq:coverage_guarantee} is marginal at each point; it does not imply that the whole field lies inside the interval band simultaneously.

%==================================================================
\section{Numerical experiments}
\label{sec:experiments}

We evaluate MoE-DeepMONet on three groups of two-dimensional PDEs.
Each group contains three operators that map a common initial field $u_0$ to the solution $u(\cdot,t_f)$ at a fixed final time.
The groups are chosen so that the operators within a group differ in their dominant physical mechanism: diffusion versus transport in the first group, transport versus linear and nonlinear reaction in the second, and dissipation, oscillation, and nonlinear transport in the third.
\meetingrev{We then use the five-operator benchmark to compare trunk designs and test individual model components.}

\subsection{Problem setup}
\label{sec:setup}

\meetingrev{All three PDE groups use the domain} $\Omega=[0,1]^2$ with $\Delta=\partial_{xx}+\partial_{yy}$.
The first group (periodic boundary conditions, $t_f=0.05$) consists of
\begin{subequations}
\label{eq:group1}
\begin{align}
\text{diffusion:}\quad & u_t=\nu\Delta u, \\
\text{advection:}\quad & u_t=-a_xu_x-a_yu_y, \\
\text{advection--diffusion:}\quad & u_t=\nu\Delta u-a_xu_x-a_yu_y ,
\end{align}
\end{subequations}
with diffusivity $\nu$ and advection velocity $\mathbf a=(a_x,a_y)$.
The second group (periodic boundary conditions, $t_f=0.039$) consists of advection--diffusion (AD), advection--diffusion--reaction (ADR), and the Allen--Cahn (AC) equation,
\begin{subequations}
\label{eq:group2}
\begin{align}
\text{AD:}\quad & u_t=\nu\Delta u-a_xu_x-a_yu_y, \\
\text{ADR:}\quad & u_t=\nu\Delta u-a_xu_x-a_yu_y+\rho\,\chi(\mathbf x)\,u, \qquad \chi(\mathbf x)=\cos(2\pi x)\cos(2\pi y), \\
\text{AC:}\quad & u_t=\kappa\Delta u+\frac{u-u^3}{\kappa},
\end{align}
\end{subequations}
where the reaction rate $\rho$ multiplies a spatially varying profile, so that ADR is not a rescaling of AD, and $\kappa$ controls both the interface width and the reaction strength of AC.
The third group (homogeneous Dirichlet boundary conditions, $t_f=0.25$) consists of
\begin{subequations}
\label{eq:group3}
\begin{align}
\text{heat:}\quad & u_t=\nu_h\Delta u, \\
\text{wave:}\quad & u_{tt}=c^2\Delta u,\qquad u_t(\cdot,0)=0, \\
\text{Burgers:}\quad & u_t=\nu_b\Delta u-\tfrac12\bigl[\partial_x(u^2)+\partial_y(u^2)\bigr],
\end{align}
\end{subequations}
with diffusivities $\nu_h$ and $\nu_b$ and wave speed $c$.
Table~\ref{tab:pde_protocol} lists the initial fields and the parameter ranges.
Reference solutions are computed by exact Fourier propagation for the linear periodic problems, by Strang splitting with exact reaction substeps for ADR and AC, by modal solutions for heat and wave, and by a second-order conservative finite-difference scheme with Strang splitting for Burgers; details and convergence checks are given in~\ref{app:pde_data}.

\begin{table}[!htbp]
\footnotesize
\centering
\caption{Initial fields, final times, and physical parameters of the three PDE groups. All parameters are sampled uniformly from the given ranges.}
\label{tab:pde_protocol}
\renewcommand{\arraystretch}{1.25}
\begin{tabular}{>{\raggedright\arraybackslash}p{0.2\textwidth}>{\raggedright\arraybackslash}p{0.37\textwidth}>{\raggedright\arraybackslash}p{0.33\textwidth}}
\toprule
Group & Initial fields & Final time and physical parameters \\
\midrule
Diffusion, advection, advection--diffusion & Periodized Gaussians with center in $[0.2,0.8]^2$ and width parameter in $[0.02,0.08]$ & $t_f=0.05$; $\nu\in[0.20,0.30]$, $a_x\in[3.5,4.5]$, $a_y\in[1.5,2.5]$ \\
AD, ADR, Allen--Cahn & Random Fourier background mixed with two elliptical Gaussians, bounded by $\tanh$ (Eq.~\eqref{eq:group2_initial}) & $t_f=0.039$; $\nu\in[0.04,0.08]$, $(a_x,a_y)=(3.0,1.5)$, $\rho\in[12,14]$, $\kappa\in[0.055,0.085]$ \\
Heat, wave, Burgers & Nine sine modes with indices $1\le n_1,n_2\le3$; at most 30\% of the energy in modes with $\max(n_1,n_2)=3$ (Eq.~\eqref{eq:group3_initial}) & $t_f=0.25$; $\nu_h\in[0.02,0.06]$, $c\in[0.8,1.5]$, $\nu_b\in[0.01,0.03]$ \\
\bottomrule
\end{tabular}
\end{table}

For every group, the training data are generated in the same way, and all fields are stored on $64\times64$ grids.
Each group contains 600 training, 100 validation, and 100 test initial fields, and every initial field is propagated by all three operators of its group; operators that contain the same coefficient (for example $\nu$ in diffusion and advection--diffusion) use the same value for a given initial field (\ref{app:pde_data}).
The input $\mathbf f$ is the initial field on the grid, and the parameter vector $\boldsymbol\theta\in\mathbb R^4$ contains the physical parameters of the operator with unused entries set to zero (\ref{app:implementation}).
Inputs and outputs are normalized by the mean and standard deviation of all training fields of the group.

We train a separate MoE-DeepMONet for each group of three PDE operators and compare it with two baselines.
\emph{Single-operator DeepONets} are three DeepONets, one trained separately for each operator; this is the standard practice and requires about three times as many parameters in total.
\emph{MODNO}~\cite{zhang2024modno} shares one branch and assigns a separate trunk to each operator; following~\cite{zhang2024modno}, the trunks and the shared branch are updated alternately, and since MODNO has no separate parameter input, the physical parameters are appended to the pooled branch features.
The trunk widths are chosen so that MODNO and MoE-DeepMONet have nearly the same number of parameters.
Since the inputs are two-dimensional fields, all three models use the same convolutional neural network (CNN) as branch network; MoE-DeepMONet uses $K=4$ experts and latent width $p=64$.
Architectures and parameter counts are listed in Table~\ref{tab:pde_implementation} of~\ref{app:implementation}.

\meetingrev{All models use the same data splits and epoch budget. Table~\ref{tab:pde_implementation} gives the number of optimizer updates under each training schedule.}
Each model is trained with Adam for 600 epochs and three random initializations on the same data splits, using the loss in Eq.~\eqref{eq:loss}; the load-balancing term applies only to MoE-DeepMONet.
For every sample, 256 grid points are drawn at random in each epoch and complemented by their two grid neighbors, which gives $N_q=768$ query points.
Accuracy is measured by the relative $L^2$ error of a test field in physical units,
\begin{equation}
  e_i=\frac{\|\hat{\mathbf u}_i-\mathbf u_i\|_2}{\|\mathbf u_i\|_2+\varepsilon},
  \qquad
  \bar e_m=\frac{1}{N_{\mathrm{test}}}\sum_{i=1}^{N_{\mathrm{test}}}e_i,
  \qquad
  \bar e=\frac1M\sum_{m=1}^{M}\bar e_m ,
  \label{eq:rel_l2}
\end{equation}
where $\mathbf u_i$ and $\hat{\mathbf u}_i$ are the reference and predicted solutions on the full $64\times64$ grid, $\bar e_m$ is the mean over the $N_{\mathrm{test}}=100$ test fields of operator $m$, $\bar e$ is \meetingrev{the equally weighted average across the three operators}, and $\varepsilon=10^{-8}$ prevents division by zero.
\meetingrev{We compute $\bar e_m$ and $\bar e$ separately for each training seed. For each quantity, we report the mean and sample standard deviation of the three resulting values.}

\subsection{Prediction accuracy}
\label{sec:accuracy}

Table~\ref{tab:pde_results} summarizes the test errors.
MoE-DeepMONet attains the lowest operator-averaged error $\bar e$ in all three groups, with $1.69$ million parameters compared with $5.06$ million for the three single-operator DeepONets and $1.69$ million for MODNO.

\begin{table}[!htbp]
\footnotesize
\centering
\caption{Relative $L^2$ test errors (\%) for the three PDE groups, given as mean $\pm$ sample standard deviation over three random initializations. \meetingrev{For each initialization, $\bar e$ is the equally weighted average over the three operators in Eq.~\eqref{eq:rel_l2}.} The parameter count of the single-operator DeepONets is the total of the three networks. Bold marks the lowest mean in each column of a group.}
\label{tab:pde_results}
\renewcommand{\arraystretch}{1.25}
\begin{tabular}{l r c c c c}
\toprule
\multicolumn{6}{l}{\textit{Group 1: diffusion, advection, advection--diffusion}} \\
Model & Parameters & \meetingrev{\makecell{Across operators\\$(\bar e)$}} & Diffusion & Advection & Advection--diffusion \\
\midrule
MoE-DeepMONet & 1,693,760 & \best{1.98 $\pm$ 0.22} & \best{1.16 $\pm$ 0.18} & \best{3.19 $\pm$ 0.32} & \best{1.59 $\pm$ 0.14} \\
Single-operator DeepONets & 5,056,575 & 2.29 $\pm$ 0.12 & 1.24 $\pm$ 0.13 & 3.87 $\pm$ 0.16 & 1.78 $\pm$ 0.09 \\
MODNO & 1,693,892 & 3.94 $\pm$ 0.11 & 2.47 $\pm$ 0.16 & 6.24 $\pm$ 0.04 & 3.10 $\pm$ 0.12 \\
\midrule
\multicolumn{6}{l}{\textit{Group 2: advection--diffusion, advection--diffusion--reaction, Allen--Cahn}} \\
Model & Parameters & \meetingrev{\makecell{Across operators\\$(\bar e)$}} & AD & ADR & AC \\
\midrule
MoE-DeepMONet & 1,693,760 & \best{4.45 $\pm$ 0.11} & \best{4.22 $\pm$ 0.13} & \best{4.32 $\pm$ 0.20} & \best{4.80 $\pm$ 0.02} \\
Single-operator DeepONets & 5,056,575 & 7.79 $\pm$ 0.96 & 8.02 $\pm$ 1.27 & 6.65 $\pm$ 1.18 & 8.70 $\pm$ 0.62 \\
MODNO & 1,693,892 & 5.43 $\pm$ 0.79 & 5.31 $\pm$ 0.85 & 5.30 $\pm$ 0.82 & 5.70 $\pm$ 0.70 \\
\midrule
\multicolumn{6}{l}{\textit{Group 3: heat, wave, Burgers}} \\
Model & Parameters & \meetingrev{\makecell{Across operators\\$(\bar e)$}} & Heat & Wave & Burgers \\
\midrule
MoE-DeepMONet & 1,693,760 & \best{3.84 $\pm$ 0.83} & \best{1.98 $\pm$ 0.46} & 5.02 $\pm$ 1.12 & \best{4.53 $\pm$ 0.99} \\
Single-operator DeepONets & 5,056,575 & 4.18 $\pm$ 0.13 & 2.27 $\pm$ 0.39 & \best{4.50 $\pm$ 0.66} & 5.78 $\pm$ 0.14 \\
MODNO & 1,693,892 & 12.33 $\pm$ 0.28 & 10.70 $\pm$ 0.21 & 16.58 $\pm$ 0.75 & 9.71 $\pm$ 0.24 \\
\bottomrule
\end{tabular}
\end{table}

\begin{figure}[!htbp]
\centering
\includegraphics[width=\linewidth]{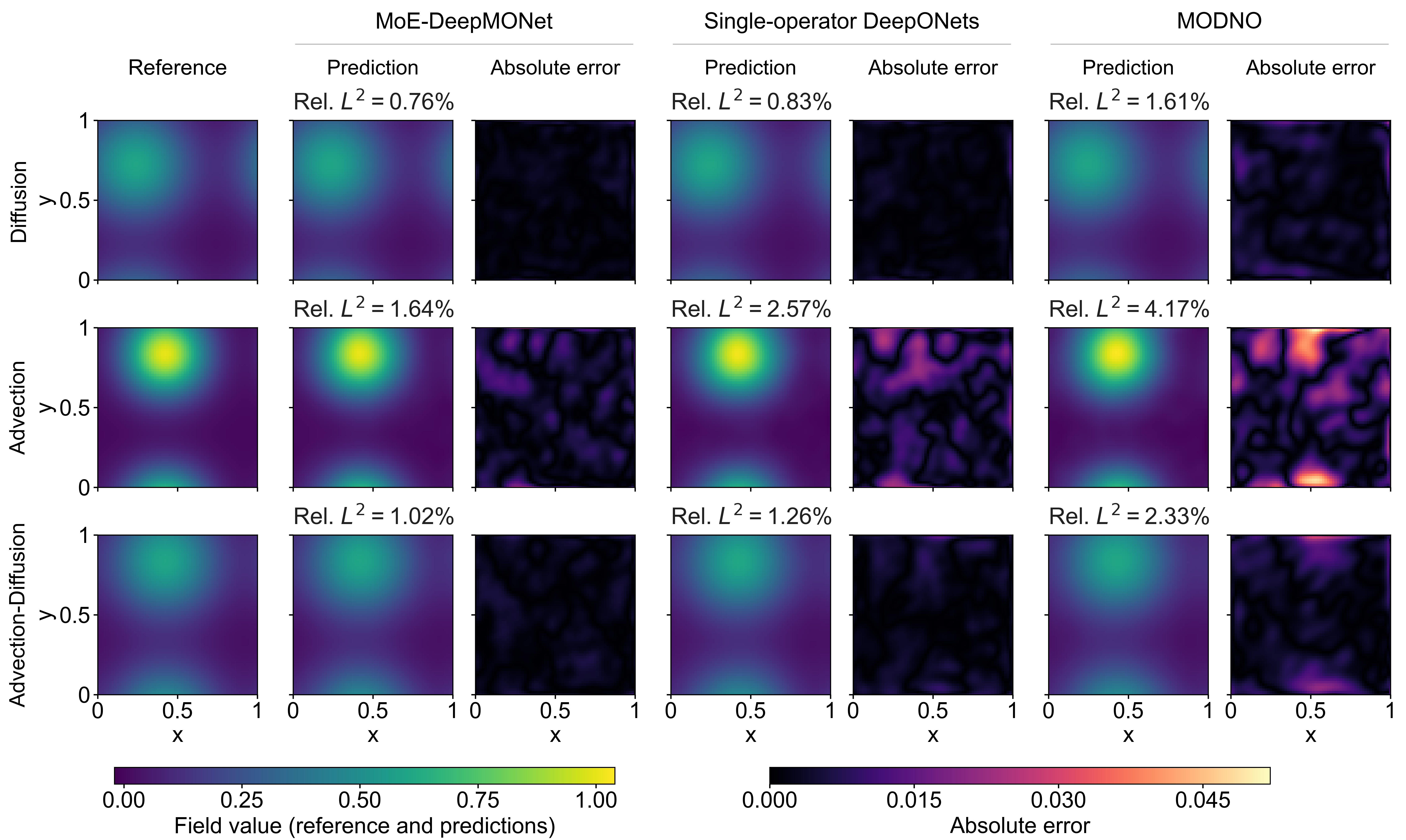}
\caption{Test sample of group 1 at $t_f=0.05$ with $\nu=0.2175$ and $(a_x,a_y)=(3.6359,2.2073)$. Rows: diffusion, advection, and advection--diffusion from the same initial field. The reference is followed by the prediction and absolute error for MoE-DeepMONet, the single-operator DeepONets, and MODNO. Percentages give the relative $L^2$ error for the displayed sample. Field values and absolute errors each share a color scale.}
\label{fig:group1}
\end{figure}

For the first group (diffusion, advection, and advection--diffusion), the operator-averaged error decreases from 2.29\% for the single-operator DeepONets and 3.94\% for MODNO to 1.98\% for MoE-DeepMONet, a reduction of 13.8\% relative to the single-operator models.
The largest gain occurs for advection, which is also the most difficult operator for all models: pure transport preserves the fine structure of the initial field and only displaces it, whereas diffusion smooths it.
Figure~\ref{fig:group1} shows a test sample.
The predictions reproduce both the displacement of the peak by advection and its broadening by diffusion; advection and advection--diffusion share the same velocity and therefore the same displacement, and the lower, broader peak of the latter reflects the additional diffusion.

\begin{figure}[!htbp]
\centering
\includegraphics[width=\linewidth]{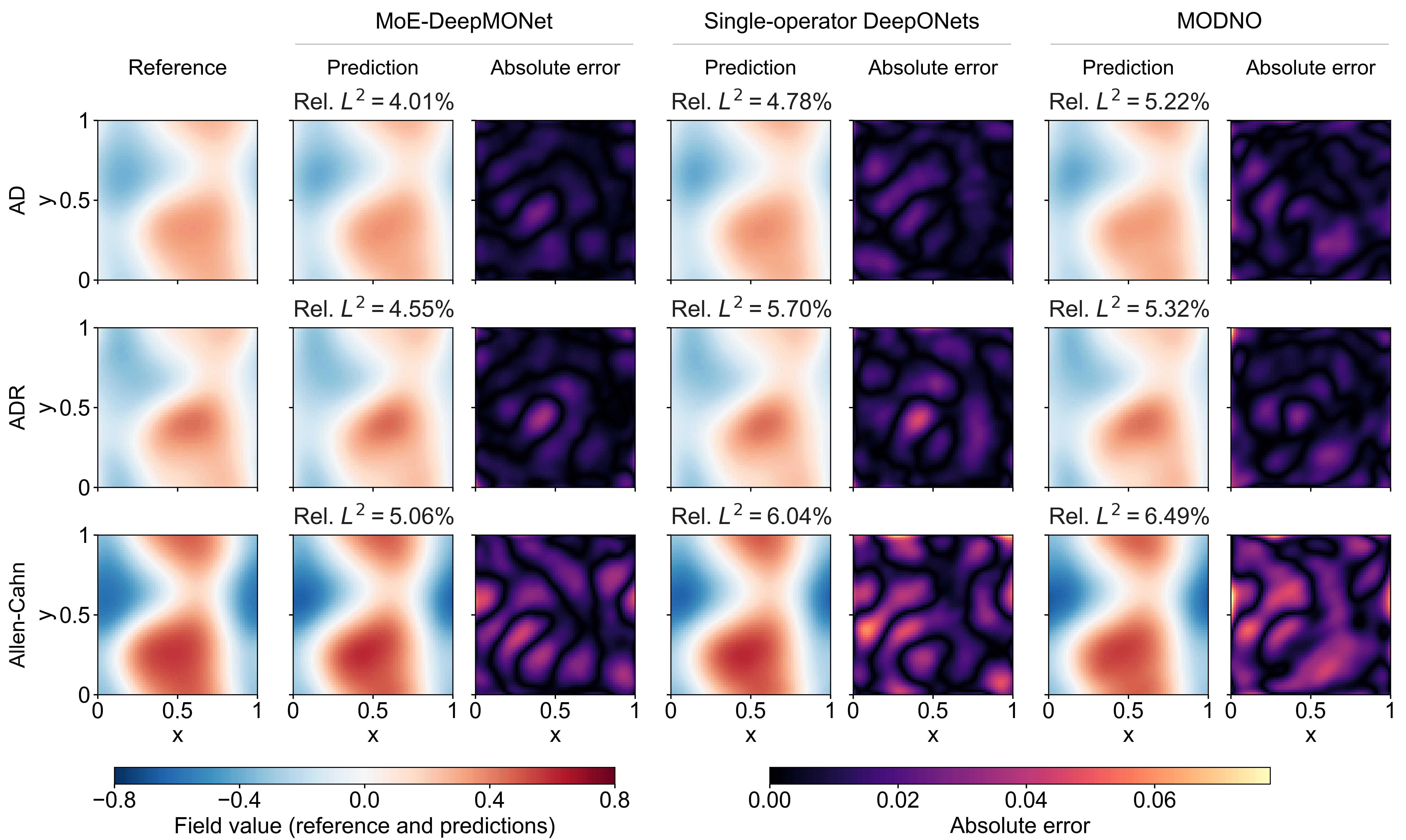}
\caption{Test sample of group 2 at $t_f=0.039$ with $\nu=0.0451$, $\rho=12.2313$, and $\kappa=0.0630$. Rows: AD, ADR, and Allen--Cahn from the same initial field. Columns as in Fig.~\ref{fig:group1}.}
\label{fig:group2}
\end{figure}

In the second group (AD, ADR, and Allen--Cahn), MoE-DeepMONet is the most accurate model for all three operators, and the operator-averaged error decreases from 7.79\% (single-operator DeepONets) and 5.43\% (MODNO) to 4.45\%, a reduction of 42.9\% relative to the single-operator models.
Both models that share a branch outperform the separate networks in this group, which suggests that the transport component common to AD and ADR benefits from shared input features.
MoE-DeepMONet also shows the smallest variation between initializations.
In the test sample of Fig.~\ref{fig:group2}, the spatially varying reaction redistributes the amplitude of ADR relative to AD, and Allen--Cahn sharpens the positive and negative regions without transport; the prediction reproduces these patterns, with errors concentrated near the steepest gradients.

\begin{figure}[!htbp]
\centering
\includegraphics[width=\linewidth]{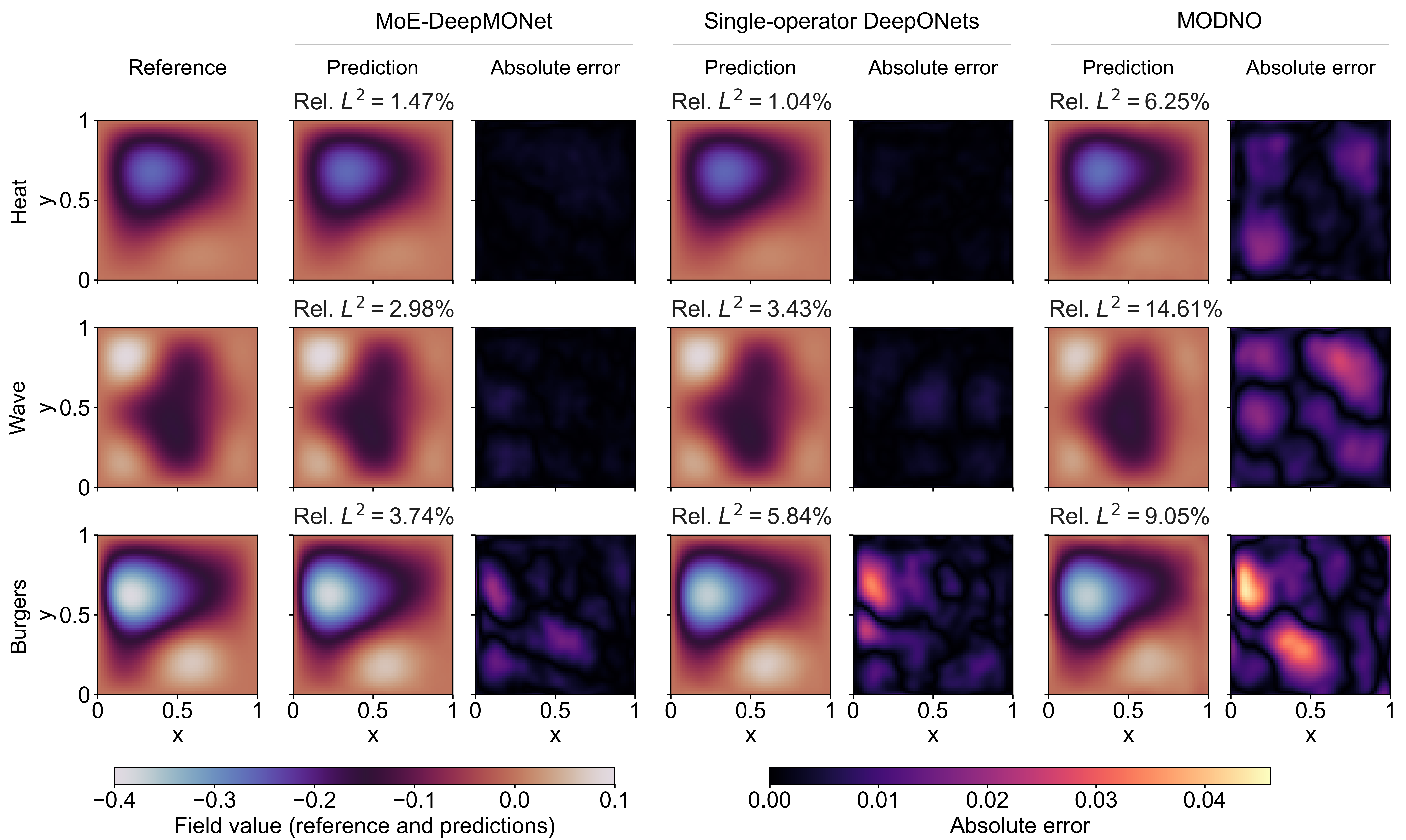}
\caption{Test sample of group 3 at $t_f=0.25$ with $\nu_h=0.0548$, $c=0.9471$, and $\nu_b=0.0156$. Rows: heat, wave, and Burgers from the same initial field. Columns as in Fig.~\ref{fig:group1}.}
\label{fig:group3}
\end{figure}

For the third group (heat, wave, and Burgers), the operator-averaged error is 3.84\% for MoE-DeepMONet, 4.18\% for the single-operator DeepONets, and 12.33\% for MODNO.
MoE-DeepMONet is more accurate for heat and Burgers, whereas the single-operator DeepONet is more accurate for the wave equation (4.50\% versus 5.02\%).
MoE-DeepMONet uses 66.5\% fewer parameters than the three single-operator DeepONets combined.
Heat is the easiest operator for both models because diffusion damps the higher modes. Wave propagation modulates the modal amplitudes and can reverse their signs, while the nonlinear Burgers flux couples the modes.
Figure~\ref{fig:group3} shows a test sample: the smooth heat solution, the rearranged positive and negative regions of the wave solution, and the concentrated negative region of the Burgers solution are all captured, and the largest local errors appear for Burgers.

MODNO has nearly the same number of parameters as MoE-DeepMONet and the highest operator-averaged error in groups 1 and 3.
At this budget, each MODNO operator has one trunk with two hidden layers of width 170 and $p=64$ basis functions, whereas every operator of MoE-DeepMONet can draw on all four experts and thus on $Kp=256$ shared basis functions (Eq.~\eqref{eq:expanded_prediction}); this is consistent with the parameter argument of Eq.~\eqref{eq:param_count}, although the experiments do not isolate this effect from the different training procedures.

\subsection{\meetingrev{Conformal uncertainty quantification}}
\label{sec:uq}

For each PDE group, we trained one quantile MoE-DeepMONet with initialization seed 1337. It used the same training data, branch and trunk architecture, and per-run training budget as the point model, with the quantile objective of Section~\ref{sec:cqr} at $\alpha=0.05$.
For calibration and testing, 200 additional calibration fields and 200 additional test fields are generated for every operator from the same distributions.
We calibrate the prediction intervals separately for each operator at each point of the $64\times64$ grid.
We report the prediction interval coverage probability (PICP) and the normalized mean prediction interval width (NMPIW),
\begin{equation}
  \mathrm{PICP}_m=\frac{1}{n_{\mathrm{test}}J}\sum_{i=1}^{n_{\mathrm{test}}}\sum_{j=1}^{J}\mathbf 1\bigl\{y_i(\mathbf x_j)\in C_m(\mathbf f_i,\boldsymbol\theta_i;\mathbf x_j)\bigr\},
  \qquad
  \mathrm{NMPIW}_m=\frac{1}{s_m\,n_{\mathrm{test}}J}\sum_{i=1}^{n_{\mathrm{test}}}\sum_{j=1}^{J}\bigl|C_m(\mathbf f_i,\boldsymbol\theta_i;\mathbf x_j)\bigr|,
  \label{eq:picp}
\end{equation}
where $J$ is the number of grid points, $|C|$ is the interval length, and $s_m$ is the standard deviation of the training outputs of operator $m$.
The same metrics evaluated for the uncalibrated interval $[\hat q^{\mathrm{lo}}_m,\hat q^{\mathrm{hi}}_m]$ show the effect of calibration.

\begin{table}[!htbp]
\footnotesize
\centering
\caption{Uncertainty quantification for the PDE groups at the nominal level $1-\alpha=95\%$: prediction interval coverage probability (PICP, \%) and normalized mean prediction interval width (NMPIW) of Eq.~\eqref{eq:picp}, before and after conformal calibration. Each operator is evaluated on 200 test fields.}
\label{tab:pde_uq}
\renewcommand{\arraystretch}{1.25}
\begin{tabular}{l l c c c c}
\toprule
& & \multicolumn{2}{c}{PICP (\%)} & \multicolumn{2}{c}{NMPIW} \\
\cmidrule(lr){3-4}\cmidrule(lr){5-6}
Group & Operator & Uncalibrated & CQR & Uncalibrated & CQR \\
\midrule
1 & Diffusion & 85.51 & 95.16 & 0.0411 & 0.0601 \\
  & Advection & 88.95 & 95.39 & 0.1262 & 0.1484 \\
  & Advection--diffusion & 85.04 & 94.94 & 0.0531 & 0.0797 \\
\midrule
2 & AD & 80.53 & 95.41 & 0.1792 & 0.2938 \\
  & ADR & 81.65 & 95.19 & 0.1845 & 0.2942 \\
  & Allen--Cahn & 83.61 & 95.27 & 0.2088 & 0.3072 \\
\midrule
3 & Heat & 93.63 & 94.39 & 0.2475 & 0.2480 \\
  & Wave & 90.65 & 94.81 & 0.4848 & 0.5925 \\
  & Burgers & 94.68 & 95.29 & 0.4056 & 0.4158 \\
\bottomrule
\end{tabular}
\end{table}

Table~\ref{tab:pde_uq} shows that the uncalibrated quantile model undercovers for all nine operators, with PICP between 80.53\% and 94.68\%.
After calibration, the PICP lies between 94.39\% and 95.41\%, close to the nominal 95\%.
For heat and wave, whose calibrated PICP is slightly below 95\%, the 95\% bootstrap confidence intervals of the PICP over the test fields (2000 resamples) are 93.44--95.25\% and 93.61--95.91\% and include the nominal level.
The size of the correction reflects how strongly the quantile model undercovers.
In group 2, where the uncalibrated coverage is lowest (80.53--83.61\%), calibration increases the NMPIW by 47--64\%; in group 3, the uncalibrated intervals of heat and Burgers are already close to the nominal coverage, and calibration changes their width by less than 3\%.
The calibrated widths differ between operators (for example, 0.0601 for diffusion and 0.5925 for wave), so the prediction intervals also indicate which operators are predicted with larger uncertainty.

\subsection[Architecture comparisons and ablations on the five-operator benchmark]{\meetingrev{Architecture comparisons and ablations on the five-operator benchmark}}
\label{sec:ode_architecture}

\meetingrev{The PDE experiments compare the accuracy of the complete models in predicting two-dimensional solution fields at a fixed final time. To examine individual choices in the shared trunk, we use a five-operator benchmark that retains the PDE model's expert-level FiLM modulation, conditional gating, and operator-specific projections. The antiderivative maps an input function to its integral curve. For the pendulum, Van der Pol, Lorenz, and SIR systems, the initial state and physical parameters determine the time trajectory of one state variable. All five tasks predict a scalar response at points along a single coordinate. The tasks span integration, oscillations, and transient dynamics, so we can examine how each trunk design affects different responses on a fixed data split. For each training seed, we average the relative $L^2$ error over 200 test curves for each operator, then average equally over the five operators to obtain $\bar e$. The equations, data distributions, and training settings are given in~\ref{app:ode_main}.}

\meetingrev{Table~\ref{tab:ode_main} compares four DeepONet configurations, each with a total of about 190,000 parameters. Three configurations share one input branch across all five operators. MoE-DeepMONet combines four shared trunk experts, Shared FiLM DeepONet uses a single wider conditioned trunk, and MODNO assigns a separate trunk to each operator. The fourth configuration trains a complete DeepONet for each operator. All four use the same data split and train for 800 epochs. MoE-DeepMONet makes 40,000 joint optimizer updates, while MODNO alternates between branch and trunk updates for a total of 80,000. Averaged over three training seeds, $\bar e$ was lowest for MoE-DeepMONet at 2.59\%. Among the baselines, Shared FiLM DeepONet came closest to the mean error of MoE-DeepMONet, at 2.84\%.}

\begin{table}[!htbp]
\small\centering
\captionsetup{labelfont={color=black}}
\caption{\meetingrev{Test errors for four DeepONet configurations on the five-operator benchmark. Error entries are means $\pm$ sample standard deviations over three training seeds. Relative $L^2$ errors are reported in percent. The last column reports test MSE on the original output scale, averaged equally across the five operators.}}
\label{tab:ode_main}
\color{black}
\setlength{\tabcolsep}{2.5pt}
\renewcommand{\arraystretch}{1.32}
\resizebox{\textwidth}{!}{%
\begin{tabular}{l r c c c c c c c}
\toprule
Model & Parameters & \makecell{Across operators\\$(\bar e)$} & Antideriv. & Pendulum & Van der Pol & Lorenz & SIR & \makecell{MSE\\($\times10^{-2}$)} \\
\midrule
MoE-DeepMONet & 189,760 & \best{2.59 $\pm$ 0.07} & \best{0.50 $\pm$ 0.02} & \best{2.23 $\pm$ 0.33} & \best{8.16 $\pm$ 0.15} & \best{0.98 $\pm$ 0.03} & \best{1.05 $\pm$ 0.08} & \best{1.01 $\pm$ 0.05} \\
\makecell[l]{Shared FiLM\\DeepONet} & 189,500 & 2.84 $\pm$ 0.31 & 0.53 $\pm$ 0.01 & 3.04 $\pm$ 0.50 & 8.19 $\pm$ 0.87 & 1.14 $\pm$ 0.17 & 1.32 $\pm$ 0.03 & 1.13 $\pm$ 0.29 \\
MODNO & 190,286 & 5.98 $\pm$ 0.35 & 0.88 $\pm$ 0.03 & 9.05 $\pm$ 1.40 & 12.74 $\pm$ 0.53 & 2.82 $\pm$ 0.21 & 4.42 $\pm$ 0.43 & 3.81 $\pm$ 0.42 \\
\makecell[l]{Single-operator\\DeepONets} & 190,485 & 4.26 $\pm$ 0.23 & 0.51 $\pm$ 0.03 & 3.44 $\pm$ 0.62 & 11.37 $\pm$ 1.31 & 1.46 $\pm$ 0.15 & 4.50 $\pm$ 0.05 & 1.49 $\pm$ 0.21 \\
\bottomrule
\end{tabular}}
\end{table}

\meetingrev{Table~\ref{tab:ode_core_ablation} examines seven architectural and training choices using a single training seed and a fixed data split. Holding the width of each expert fixed, one, two, and four experts gave $\bar e$ values of 3.14\%, 2.55\%, and 2.55\%, respectively. Increasing the number of experts from four to eight increased the parameter count by about 70\% and reduced the error to 2.42\%. We chose four experts as the reference configuration to balance the capacity of the expert bank, prediction error, and parameter cost. We then matched the total parameter counts of the baselines in Table~\ref{tab:ode_main} to this configuration. Thus, the expert-count comparison holds the width of each expert fixed, whereas the wider single trunk of Shared FiLM DeepONet tests how to allocate a comparable total parameter budget.}

\begin{table}[!htbp]
\footnotesize\centering
\captionsetup{labelfont={color=black}}
\caption{\meetingrev{Architectural and training ablations on the five-operator benchmark. All comparisons use a fixed data split and one training seed, with the same error metrics as in Table~\ref{tab:ode_main}. Asterisks mark the reference settings. Bold marks the lowest error in each column within each group.}}
\label{tab:ode_core_ablation}
\color{black}
\setlength{\tabcolsep}{2.1pt}
\renewcommand{\arraystretch}{1.07}
\resizebox{\textwidth}{!}{%
\begin{tabular}{@{}l l r c c c c c c c@{}}
\toprule
Component & Variant & Parameters & \makecell{Across operators\\$(\bar e)$} & Antideriv. & Pendulum & \makecell{Van der\\Pol} & Lorenz & SIR & \makecell{MSE\\($\times10^{-2}$)} \\
\midrule
\makecell[l]{Number of\\experts} & $K=1$ & 89,632 & 3.14 & 0.47 & 3.50 & 9.14 & 1.32 & 1.28 & 1.34 \\
 & $K=2$ & 123,008 & 2.55 & 0.51 & 2.17 & 7.85 & 0.99 & 1.22 & 0.96 \\
 & $K=4^{\ast}$ & 189,760 & 2.55 & 0.53 & \best{1.90} & 8.20 & 0.95 & 1.14 & 0.95 \\
 & $K=8$ & 323,264 & \best{2.42} & \best{0.42} & 2.22 & \best{7.66} & \best{0.91} & \best{0.90} & \best{0.87} \\
\midrule
Gate & Uniform weights & 189,632 & 2.89 & 0.47 & 2.36 & 8.59 & 1.06 & 1.96 & 1.01 \\
 & Linear, soft$^{\ast}$ & 189,760 & \best{2.55} & 0.53 & \best{1.90} & \best{8.20} & \best{0.95} & \best{1.14} & \best{0.95} \\
 & Linear, top-2 & 189,760 & 2.67 & \best{0.39} & 2.35 & 8.30 & 1.10 & 1.23 & 1.13 \\
 & Two-layer MLP, soft & 192,000 & 2.82 & 0.50 & 2.57 & 8.60 & 1.20 & 1.21 & 1.27 \\
\midrule
Temperature and & $\tau_{\mathrm{end}}=0.7$, $\lambda_{\mathrm{LB}}=0$ & 189,760 & 2.54 & 0.52 & 1.88 & 8.20 & 0.96 & 1.15 & 0.95 \\
load balancing & $\tau_{\mathrm{end}}=0.5$, $\lambda_{\mathrm{LB}}=0$ & 189,760 & 2.54 & 0.52 & \best{1.87} & 8.21 & 0.95 & 1.15 & 0.95 \\
 & $\tau_{\mathrm{end}}=0.3$, $\lambda_{\mathrm{LB}}=0^{\ast}$ & 189,760 & 2.55 & 0.53 & 1.90 & 8.20 & 0.95 & 1.14 & 0.95 \\
 & $\tau_{\mathrm{end}}=0.3$, $\lambda_{\mathrm{LB}}=10^{-3}$ & 189,760 & \best{2.53} & 0.54 & 1.91 & \best{8.14} & 0.95 & \best{1.13} & \best{0.92} \\
 & $\tau_{\mathrm{end}}=0.3$, $\lambda_{\mathrm{LB}}=10^{-2}$ & 189,760 & 2.76 & 0.52 & 2.37 & 8.57 & 1.17 & 1.16 & 1.29 \\
 & $\tau_{\mathrm{end}}=0.5$, $\lambda_{\mathrm{LB}}=10^{-2}$ & 189,760 & 2.78 & 0.55 & 2.40 & 8.59 & 1.17 & 1.18 & 1.29 \\
\midrule
Projection $\mathbf P_m$ & Full$^{\ast}$ & 189,760 & \best{2.55} & \best{0.53} & \best{1.90} & 8.20 & \best{0.95} & \best{1.15} & \best{0.95} \\
 & Diagonal & 169,600 & 2.80 & 0.57 & 2.85 & 8.05 & 1.28 & 1.25 & 1.21 \\
 & Identity & 169,280 & 2.84 & 0.56 & 2.91 & \best{7.95} & 1.50 & 1.29 & 1.32 \\
\midrule
FiLM position & Before mixing$^{\ast}$ & 189,760 & \best{2.55} & \best{0.53} & \best{1.90} & \best{8.20} & \best{0.95} & 1.15 & \best{0.95} \\
 & After mixing & 189,760 & 2.65 & 0.53 & 2.26 & 8.29 & 1.11 & \best{1.05} & 1.19 \\
\midrule
Loss & MSE$^{\ast}$ & 189,760 & 2.55 & \best{0.53} & 1.90 & 8.20 & 0.95 & \best{1.14} & 0.95 \\
 & Relative MSE & 189,760 & 2.75 & 0.62 & \best{1.45} & 8.89 & 1.48 & 1.30 & 1.50 \\
 & MSE + Sobolev ($H^1$) & 189,760 & \best{2.49} & 0.61 & 1.99 & \best{7.57} & \best{0.86} & 1.42 & \best{0.78} \\
\midrule
\makecell[l]{Training\\schedule} & Joint training$^{\ast}$ & 189,760 & \best{2.55} & 0.53 & \best{1.90} & \best{8.20} & \best{0.95} & \best{1.14} & \best{0.95} \\
 & \makecell[l]{Curriculum (operators\\added sequentially)} & 189,760 & 5.14 & \best{0.40} & 3.05 & 15.03 & 2.63 & 4.61 & 3.53 \\
 & Round-robin pretraining & 189,760 & 3.40 & 0.57 & 2.96 & 10.39 & 1.45 & 1.64 & 1.68 \\
\bottomrule
\end{tabular}}
\end{table}

\meetingrev{With four experts and uniform gate weights, FiLM still modulates each expert's features according to the operator and its physical parameters, but the four experts enter the prediction in equal proportions. Learning these proportions with a linear soft gate reduced $\bar e$ from 2.89\% to 2.55\%. Here, linear refers to the map from the condition vector to the gate logits. The parameter encoder is nonlinear, and softmax converts the logits to weights, so a linear readout can yield mixing proportions that vary nonlinearly with the physical parameters. After 800 epochs, the linear gate had both lower training MSE on standardized outputs and lower validation relative $L^2$ error averaged across operators than the two-layer gate. The additional layer gave no fitting advantage in this run. Figure~\ref{fig:gating_params} shows how the mean gate weights vary with physical parameters within each of the parameterized operator families. For the pendulum, for example, the expert with the highest mean weight in a bin shifts from E4 to E3 as $\mu$ increases.}

\meetingrev{Without a load-balancing penalty, varying the final gate temperature had little effect on $\bar e$. At the same final temperature, a stronger penalty gave a higher error. The projection and FiLM comparisons show how operator conditioning acts at different stages of feature combination. Even with operator information in both FiLM and the gate, the full projection gave a lower mean error across operators than either a diagonal or an identity projection. The full projection allows each trunk feature to couple to several branch coefficients, whereas a diagonal projection can only rescale the corresponding coefficient. The position of FiLM also determines which feature scales can differ across experts. Before mixing, each expert has its own scale for a given feature. After mixing, the contributions of all experts to that feature share one scale. Applying FiLM before mixing gave the lower mean error in this comparison.}

\meetingrev{Adding a penalty on the slope difference between the predicted and reference curves to the MSE reduced $\bar e$ from 2.55\% to 2.49\%. Errors fell for Van der Pol and Lorenz but rose for the antiderivative, pendulum, and SIR, so the gains from slope matching depended on the task. All four configurations in Table~\ref{tab:ode_main} use ordinary MSE on standardized outputs as their prediction loss. At the same number of optimizer updates, joint training on all five operators from the first epoch gave a lower mean error across operators than either introducing operators progressively or cycling through them one at a time during pretraining. The loss definitions and training schedules are given in~\ref{app:ablation}.}

\meetingrev{Finally, we examine how the pretrained model adapts to a new operator. In two experiments with the same training seed, we held out either Van der Pol or the pendulum during pretraining. When only the new operator's embedding and projection are trained, the embedding adjusts the expert features and their mixing proportions through the existing FiLM maps and gate, while the projection recombines the branch coefficients. Low-rank adaptation (LoRA)~\cite{hu2022lora} also allows the feature transformations in the branch and trunk to change through low-rank updates enabled only for the new operator. The pretrained weights remain frozen. These additional updates lowered the test error for both held-out operators relative to training only the embedding and projection, using 19.6\% as many trainable parameters as full fine-tuning (Table~\ref{tab:adaptation}).}

%==================================================================
\section{Conclusion}
\label{sec:conclusion}

We proposed MoE-DeepMONet, a DeepONet for learning several PDE solution operators with one model.
The model shares a bank of trunk experts across equations and uses the operator index and physical parameters to modulate and combine their features.
An equation-specific projection couples the shared branch coefficients to the resulting trunk basis.
The expansion in Eq.~\eqref{eq:expanded_prediction} shows that each PDE is represented in its own condition-dependent subspace of a common dictionary of basis functions. \meetingrev{With the expert bank fixed, each additional PDE adds $p^2+d_e$ parameters to the point model.}

The experiments support this design.
On three groups of two-dimensional PDEs, MoE-DeepMONet achieved lower operator-averaged errors than separately trained DeepONets with about one third of their parameters (reductions of 13.8\%, 42.9\%, and 8.1\%), and it was more accurate than MODNO with nearly the same number of parameters in all three groups.
Combined with conformalized quantile regression, it provided prediction intervals with empirical \meetingrev{pointwise} coverage between 94.4\% and 95.4\% at the nominal 95\% level for all nine operators.
\meetingrev{On the five-operator benchmark, MoE-DeepMONet achieved the lowest operator-averaged relative $L^2$ error among the four DeepONet configurations. The ablations further examined how this error varied with the number of experts, the choice of mixing rule, and the form of the operator-specific projection.}

Several limitations remain.
In the heat--wave--Burgers group, MoE-DeepMONet had lower mean errors than the single-operator DeepONets for the heat and Burgers equations, while the single-operator DeepONet had a lower mean error for the wave equation.
In each PDE group, the models predict the solution field at a single final time. Extending the model to space--time prediction, larger families of PDEs, and PDE operators beyond those used in training would broaden this evaluation.
Building on the routing analysis, future work could examine how each expert's contribution to the predicted solution varies with physical parameters and how this relates to the dynamics of the governing equation.

%==================================================================
\section*{Data availability}
The data and code will be made available upon acceptance of the manuscript.

\section*{Declaration of generative AI and AI-assisted technologies in the manuscript preparation process}
During the preparation of this work, the authors used ChatGPT and Claude for assistance with manuscript writing and language editing. After using these tools, the authors reviewed and edited the content as needed and take full responsibility for the content of the article.

\section*{Declaration of competing interest}
The authors declare that they have no known competing financial interests or personal relationships that could have appeared to influence the work reported in this paper.

\section*{CRediT authorship contribution statement}
\textbf{Haoguang Wang:} Conceptualization, Methodology, Software, Investigation, Formal analysis, Writing -- original draft, Validation, Data curation, Visualization, Writing -- review \& editing.
\textbf{Bongseok Kim:} Data curation, Software, Investigation, Writing -- review \& editing, Formal analysis, Methodology, Visualization.
\textbf{Christian Moya:} Conceptualization, Investigation, Writing -- original draft, Writing -- review \& editing, Methodology, Validation, Visualization, Software, Formal analysis, Data curation.
\textbf{Guang Lin:} Conceptualization, Methodology, Validation, Investigation, Funding acquisition, Writing -- original draft, Writing -- review \& editing, Project administration, Supervision, Resources.

\section*{Acknowledgment}
We acknowledge the support of the DARPA MATHBAC program under grant number HR0011-26-3-E152; the National Science Foundation (DMS-2533878, DMS-2053746, DMS-2134209, ECCS-2328241, CBET-2347401, and OAC-2311848); the U.S.~Department of Energy (DOE) Office of Science Advanced Scientific Computing Research program (DE-SC0023161) and Fusion Energy Sciences program (DE-SC0024583); and the SciDAC LEADS Institute.

\bibliographystyle{elsarticle-num}
\bibliography{refs}

%==================================================================
\appendix

\FloatBarrier
\section{Data generation for the PDE benchmarks}
\label{app:pde_data}

In the first group, the grid consists of the points $(i/64,j/64)$, $i,j=0,\ldots,63$.
Initial fields are periodized Gaussians $u_0(\mathbf x)=\sum_{\mathbf j\in\mathbb Z^2}\exp(-\|\mathbf x-\mathbf x_0+\mathbf j\|^2/\ell_0)$ with center $\mathbf x_0\in[0.2,0.8]^2$ and width parameter $\ell_0\in[0.02,0.08]$.
For all three operators, the solution is obtained exactly in Fourier space,
\begin{equation}
  \hat u_{\mathbf n}(t_f)=\exp\bigl[-t_f\bigl(\nu\|\mathbf k\|^2+\mathrm i\,\mathbf a\cdot\mathbf k\bigr)\bigr]\,\hat u_{\mathbf n}(0),
  \qquad \mathbf k=2\pi\mathbf n,\quad \mathbf n\in\mathbb Z^2,
  \label{eq:fourier_propagation}
\end{equation}
where $\hat u_{\mathbf n}$ denotes a Fourier coefficient, $\mathbf a=\mathbf 0$ for diffusion, and $\nu=0$ for advection.
Within a triplet, diffusion and advection--diffusion share $\nu$, and advection and advection--diffusion share $\mathbf a$.
The physical parameters of the training, validation, and test sets are generated by one-dimensional Latin hypercube designs; those of the additional calibration and UQ test fields are drawn independently and uniformly.
The relative discrepancy between the computed fields and the analytical solution of the periodized Gaussian is below $3\times10^{-7}$.

In the second group, the grid consists of the cell centers $((i+\frac12)/64,(j+\frac12)/64)$, $i,j=0,\ldots,63$.
Initial fields combine a random Fourier background
\begin{equation}
  u_{\mathrm F}(\mathbf x)=\sum_{\mathbf n\in\{-3,\ldots,3\}^2\setminus\{\mathbf 0\}}(1+\|\mathbf n\|^2)^{-5/2}\,\xi_{\mathbf n}\cos(2\pi\mathbf n\cdot\mathbf x+\zeta_{\mathbf n}),
  \qquad \xi_{\mathbf n}\sim\mathcal N(0,1),\quad \zeta_{\mathbf n}\sim\mathcal U(0,2\pi),
\end{equation}
with a localized field $u_{\mathrm L}=G_{\mathbf x_1}-G_{\mathbf x_2}$ consisting of two periodized, rotated elliptical Gaussians,
\begin{equation}
  G_{\mathbf x_c}(\mathbf x)=\sum_{\mathbf j\in\{-2,\ldots,2\}^2}\exp\Bigl[-\frac12\Bigl(\frac{r_1^2}{\sigma_{\mathrm{maj}}^2}+\frac{r_2^2}{\sigma_{\mathrm{min}}^2}\Bigr)\Bigr],
  \qquad (r_1,r_2)^{\top}=\mathbf R_{\psi}^{\top}(\mathbf x-\mathbf x_c+\mathbf j),
\end{equation}
where $\mathbf R_{\psi}$ is a rotation by an angle $\psi\sim\mathcal U(0,2\pi)$.
The first center is uniform on $\Omega$, and $\mathbf x_2=\mathbf x_1+\Delta_c(\cos\varphi,\sin\varphi)$ modulo one with $\varphi\sim\mathcal U(0,2\pi)$ and $\Delta_c\sim\mathcal U(0.24,0.38)$; both Gaussians share $\sigma_{\mathrm{maj}}\sim\mathcal U(0.16,0.24)$, $\sigma_{\mathrm{min}}\sim\mathcal U(0.10,0.14)$, and $\psi$.
With $\bar u_{\mathrm F}$ and $\bar u_{\mathrm L}$ denoting the fields standardized by their grid mean and standard deviation, $V=0.8\bar u_{\mathrm F}+0.2\bar u_{\mathrm L}$, and $\sigma_V$ the standard deviation of $V$, the initial field is
\begin{equation}
  u_0(\mathbf x)=A\tanh\Bigl(0.39\,\frac{V(\mathbf x)}{\sigma_V}+\delta\Bigr),
  \qquad A\sim\mathcal U(0.518,0.868),\quad \delta\sim\mathcal U(-0.03,0.03).
  \label{eq:group2_initial}
\end{equation}
AD is solved by Eq.~\eqref{eq:fourier_propagation}.
ADR and AC are solved by Strang splitting with time step $2.5\times10^{-4}$ (156 steps): a reaction half-step, an exact Fourier step for the linear spatial operator, and another reaction half-step.
The reaction substeps are exact, namely multiplication by $\exp(h\rho\chi)$ for ADR and $v\mapsto v/[e^{-2h/\kappa}+(1-e^{-2h/\kappa})v^2]^{1/2}$ for AC, where $h$ is the substep length.
In eight verification cases, halving the time step changed the final fields by less than $6.4\times10^{-7}$ in relative $L^2$ norm. Refining the grid to $128\times128$ for all eight cases and to $256\times256$ for four of them changed the final fields by less than $10^{-10}$ in the same norm.
In all 48 verification cases, AD conserved the spatial mean to machine precision, and the Allen--Cahn free energy $\mathcal F[u]=\int_\Omega[\kappa|\nabla u|^2/2+(u^2-1)^2/(4\kappa)]\,\mathrm d\mathbf x$ was lower at the final time than at the initial time.

In the third group, initial fields are expanded in the sine modes $\phi_{\mathbf n}(x,y)=\sin(n_1\pi x)\sin(n_2\pi y)$ with $\mathbf n=(n_1,n_2)\in\{1,2,3\}^2$.
With $\xi_{\mathbf n}\sim\mathcal N(0,1)$, raw coefficients $\hat d_{\mathbf n}=(1+\|\mathbf n\|^2)^{-3/2}\xi_{\mathbf n}$ define $v=\sum_{\mathbf n}\hat d_{\mathbf n}\phi_{\mathbf n}$.
Writing $\|\cdot\|_{\infty,h}$ for the maximum absolute value on the grid $\{(i/127,j/127)\}_{i,j=0}^{127}$, the coefficients are normalized and the first mode is perturbed,
\begin{equation}
  d_{\mathbf n}=\frac{A\,\hat d_{\mathbf n}}{\|v\|_{\infty,h}+10^{-12}}+\delta\,\delta_{n_1 1}\delta_{n_2 1},
  \qquad A\sim\mathcal U(0.4,0.8),\quad \delta\sim\mathcal U(-0.05,0.05),
\end{equation}
which preserves the homogeneous Dirichlet boundary conditions.
Let $\mathcal N_3=\{\mathbf n:\max(n_1,n_2)=3\}$ and $q_3=\sum_{\mathbf n\in\mathcal N_3}d_{\mathbf n}^2/\sum_{\mathbf n}d_{\mathbf n}^2$ be the fraction of the $L^2$ energy in these modes.
If $q_3>0.3$, the coefficients in $\mathcal N_3$ are multiplied by the factor that gives $q_3=0.3$; the resulting coefficients $\tilde d_{\mathbf n}$ are then rescaled to restore the original peak value,
\begin{equation}
  d^\star_{\mathbf n}=\tilde d_{\mathbf n}\,\frac{\|\sum_{\mathbf n'}d_{\mathbf n'}\phi_{\mathbf n'}\|_{\infty,h}}{\|\sum_{\mathbf n'}\tilde d_{\mathbf n'}\phi_{\mathbf n'}\|_{\infty,h}},
  \qquad u_0=\sum_{\mathbf n}d^\star_{\mathbf n}\phi_{\mathbf n}.
  \label{eq:group3_initial}
\end{equation}
With $\Lambda_{\mathbf n}=\pi^2\|\mathbf n\|^2$, the heat and wave solutions are
\begin{equation}
  u_{\mathrm{heat}}(\mathbf x,t_f)=\sum_{\mathbf n}d^\star_{\mathbf n}e^{-\nu_h\Lambda_{\mathbf n}t_f}\phi_{\mathbf n}(\mathbf x),
  \qquad
  u_{\mathrm{wave}}(\mathbf x,t_f)=\sum_{\mathbf n}d^\star_{\mathbf n}\cos\bigl(c\sqrt{\Lambda_{\mathbf n}}\,t_f\bigr)\phi_{\mathbf n}(\mathbf x),
\end{equation}
evaluated on the grid $(i/63,j/63)$, $i,j=0,\ldots,63$.
Burgers solutions are computed on $127\times127$ nodes with 512 Strang steps: the diffusion half-steps are exact for the discrete Dirichlet Laplacian (type-I discrete sine transform), and the convection step uses centered differences of the conservative flux with fourth-order Runge--Kutta integration; every other node is retained.
Across eight verification cases, spatial convergence was approximately second order. The maximum relative $L^2$ difference between solutions on grids with 127 and 253 nodes per direction was $3.96\times10^{-4}$. For four of these cases, doubling the number of time steps changed the solutions by at most $1.80\times10^{-7}$ in relative $L^2$ norm.
The random seeds of the training, validation, and test sets are 1437, 1537, and 2026101801.

\FloatBarrier
\section{Implementation details of the PDE experiments}
\label{app:implementation}

The parameter vector is $\boldsymbol\theta=(\nu,a_x,a_y,t_f)$ in group 1 with absent coefficients set to zero; $(\nu,a_x,a_y,0)$, $(\nu,a_x,a_y,\rho)$, and $(\kappa,0,0,0)$ for AD, ADR, and AC in group 2; and $(\nu_h,0,0,0)$, $(c,0,0,0)$, and $(\nu_b,1,0,0)$ for heat, wave, and Burgers in group 3, where the second entry of the Burgers vector is the (fixed) coefficient of the convective term.
MoE-DeepMONet and the single-operator DeepONets use these values directly in their trunks; MODNO uses them, standardized with training statistics, in its branch.

All models use the latent width $p=64$ and the same Fourier embedding of the two coordinates with 16 random frequencies.
The CNN branch has eight convolutional layers with $32,32,64,64,128,128,256,256$ output channels and Gaussian error linear unit (GELU) activations; layers 3, 5, and 7 downsample by a factor of two, and global average pooling is followed by fully connected layers of widths 256 and 64.
Each single-operator DeepONet has its own branch, FiLM-conditioned trunk, and projection.
MODNO concatenates the four standardized physical parameters with the 256 pooled branch features and has no operator embedding, FiLM layer, gate, or projection.
In each MODNO epoch, every trunk is first updated for one pass over its operator's data with the branch fixed, and the branch is then updated for one pass over the data of all operators with the trunks fixed, using separate Adam optimizers.
Table~\ref{tab:pde_implementation} lists the remaining settings.
Figures~\ref{fig:group1}--\ref{fig:group3} show test-set predictions from models trained with the first random initialization.

\begin{table}[!htbp]
\footnotesize
\centering
\caption{Architecture and training settings of the PDE experiments (identical for all three groups).}
\label{tab:pde_implementation}
\renewcommand{\arraystretch}{1.25}
\begin{tabular}{>{\raggedright\arraybackslash}p{0.27\textwidth}>{\raggedright\arraybackslash}p{0.63\textwidth}}
\toprule
Setting & Value \\
\midrule
MoE-DeepMONet trunk & $K=4$ experts with two hidden layers of width 128; $d_e=16$; fixed temperature $\tau=1$; parameter encoder $4\to32\to16$ (ReLU) \\
Single-operator DeepONet trunk & Two hidden layers of width 305 with FiLM conditioning; parameter encoder $4\to32\to16$ (ReLU) \\
MODNO trunks & One per operator, two hidden layers of width 170 \\
Parameters & MoE-DeepMONet 1,693,760; single-operator DeepONets $3\times1{,}685{,}525=5{,}056{,}575$; MODNO 1,693,892 \\
Optimizer & Adam, 600 epochs, batch size 64, no weight decay, gradient-norm clipping at 0.5; three random initializations \\
Learning rate & $10^{-3}$ (epochs 1--250), $3\times10^{-4}$ (251--400), $10^{-4}$ (401--600) \\
Loss weights & $\lambda_\nabla=0.05$; $\lambda_{\mathrm{LB}}=0.01$ for MoE-DeepMONet \\
Optimizer steps per run & MoE-DeepMONet 17,400; single-operator DeepONets 18,000 in total; MODNO 35,400 \\
Validation & At epoch 1 and every 10 epochs, operator-averaged relative $L^2$ error on complete fields; for the single-operator DeepONets, each network is selected by its own validation error \\
Quantile model & Same settings; checkpoint selected by the validation pinball loss \\
\bottomrule
\end{tabular}
\end{table}

%------------------------------------------------------------------
\FloatBarrier
\section{ODE benchmark, ablation study, and adaptation to unseen operators}
\label{app:ode}

\meetingrev{This appendix gives the data and implementation details for the five-operator comparisons in Section~\ref{sec:ode_architecture}, along with trajectory predictions, uncertainty estimates, adaptation results, and gate statistics.}

\FloatBarrier
\subsection[Problem setup and baseline implementations]{\meetingrev{Problem setup and baseline implementations}}
\label{app:ode_main}

Table~\ref{tab:ode_definitions} lists the operators.
The input $\mathbf f\in\mathbb R^{64}$ contains 64 samples of the input function for the antiderivative and the initial state, zero-padded, for the dynamical systems, namely $(\phi(0),\dot\phi(0))$, $(x(0),\dot x(0))$, $(x(0),y(0),z(0))$, and $(S(0),I(0))$; the physical parameters (none, $\mu$, $\mu$, $\varrho$, and $(\beta,\gamma)$) are zero-padded to $d_\theta=6$ entries.
Each operator has 1000 training, 200 validation, and 200 test samples with 32 query points on its coordinate interval, which is rescaled to $[0,1]$ for the network.
Reference solutions are computed by cumulative trapezoidal integration (antiderivative) and by the classical fourth-order Runge--Kutta method with 2000, 5000, 4000, and 5000 steps (pendulum, Van der Pol, Lorenz, SIR).
Parameters and outputs are standardized separately for each operator with training statistics.

\begin{table}[!htbp]
\footnotesize
\centering
\caption{Operators of the ODE benchmark.}
\label{tab:ode_definitions}
\renewcommand{\arraystretch}{1.25}
\begin{tabular}{>{\raggedright\arraybackslash}p{0.13\textwidth}>{\raggedright\arraybackslash}p{0.33\textwidth}>{\raggedright\arraybackslash}p{0.36\textwidth}>{\raggedright\arraybackslash}p{0.08\textwidth}}
\toprule
Operator & Governing equation and output & Input distribution & Interval \\
\midrule
Antiderivative & $s(x)=\int_0^x u(r)\,\mathrm dr$ & $u$: Gaussian random field with squared-exponential kernel, length scale $\ell_c\sim\mathcal U(0.1,1)$, normalized per sample & $[0,1]$ \\
Pendulum & $\ddot\phi+\mu^2\sin\phi=0$; output $\phi(t)$ & $\mu\sim\mathcal U(\pi,4\pi)$, $\phi(0)\sim\mathcal U(-1.2,1.2)$, $\dot\phi(0)\sim\mathcal U(-1,1)$ & $[0,1]$ \\
Van der Pol & $\ddot x=\mu(1-x^2)\dot x-x$; output $x(t)$ & $\mu\sim\mathcal U(0.5,2.5)$, $x(0),\dot x(0)\sim\mathcal U(-2,2)$ & $[0,8]$ \\
Lorenz & $\dot x=10(y-x)$, $\dot y=x(\varrho-z)-y$, $\dot z=xy-\frac83z$; output $x(t)$ & $\varrho\sim\mathcal U(25,35)$, $x(0)\sim\mathcal U(0.5,1.5)$, $y(0),z(0)\sim\mathcal U(-0.5,0.5)$ & $[0,2]$ \\
SIR & $\dot S=-\beta SI$, $\dot I=\beta SI-\gamma I$, $\dot R=\gamma I$; output $I(t)$ & $\beta\sim\mathcal U(0.2,0.6)$, $\gamma\sim\mathcal U(0.05,0.2)$, $I(0)\sim\mathcal U(0.01,0.1)$, $S(0)=1-I(0)$, $R(0)=0$ & $[0,30]$ \\
\bottomrule
\end{tabular}
\end{table}

For this benchmark, MoE-DeepMONet uses $p=64$, $d_e=32$, $K=4$, 16 Fourier frequencies drawn from $\mathcal N(0,(2\pi)^2)$ ($d_z=33$), an MLP branch $64\to128\to128\to64$, expert cores $33\to128\to128\to64$ (tanh), and a parameter encoder $6\to64\to32$ (ReLU); it has 189,760 parameters, 10.8\% of which belong to the five projections.
The loss is the MSE of Eq.~\eqref{eq:loss} with $\lambda_\nabla=\lambda_{\mathrm{LB}}=0$.
Training runs for 800 epochs with batches of 100 samples (20 per operator), gradient clipping at 1.0, a linear warm-up of the learning rate to $10^{-3}$ over 100 epochs followed by cosine decay to $10^{-5}$, and a temperature that decreases linearly from 1.0 to 0.3 during the first 300 epochs; validation is performed at epoch 1 and every 100 epochs.
\meetingrev{Shared FiLM DeepONet uses a single conditioned trunk with two hidden layers of width 313.}
For MODNO, the six physical parameters are appended to the branch input. The branch widths are $70\to128\to128\to64$ and the trunk widths are $33\to134\to134\to64$. The branch and trunks are trained alternately as in~\ref{app:implementation}.
In each single-operator DeepONet, the encoded physical parameters are concatenated with the Fourier query features at the trunk input. Its branch and trunk each have two hidden layers of width 83. Each network has 38,097 parameters, giving 190,485 in total.
The DeepONet baselines use the same form of fixed Fourier encoding for the query coordinate. All baselines use the same epoch-based learning-rate schedule, with checkpoints selected by validation error.
\meetingrev{The errors in Table~\ref{tab:ode_main} are averaged over three training seeds on a fixed data split.}
For the relative $L^2$ test errors in Table~\ref{tab:ode_main}, the denominator stabilizer $\varepsilon$ in Eq.~\eqref{eq:rel_l2} was $10^{-8}$ for MoE-DeepMONet, Shared FiLM DeepONet, and MODNO, and $10^{-12}$ for the single-operator DeepONets.

\begin{figure}[!htbp]
\centering
\includegraphics[width=0.7\textwidth]{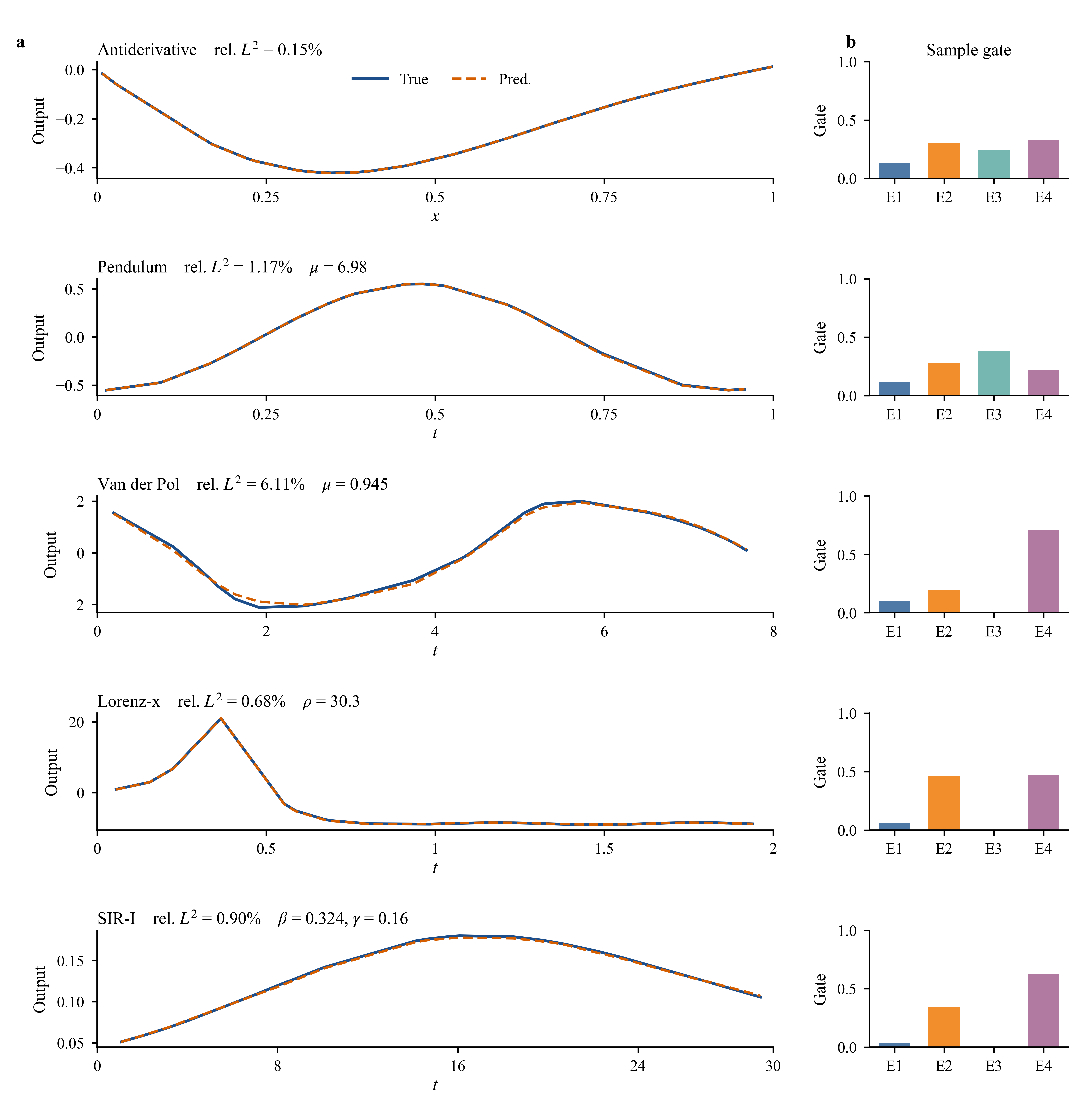}
\caption{ODE benchmark. (a) Reference and predicted test trajectories on the original coordinate interval of each operator. (b) Gating weights $g_k$ of the four experts for the same samples.}
\label{fig:ode_predictions}
\end{figure}

Figure~\ref{fig:ode_predictions} shows example test trajectories alongside the gate weights MoE-DeepMONet used to predict each trajectory.

\begin{figure}[!htbp]
\centering
\includegraphics[width=0.82\textwidth]{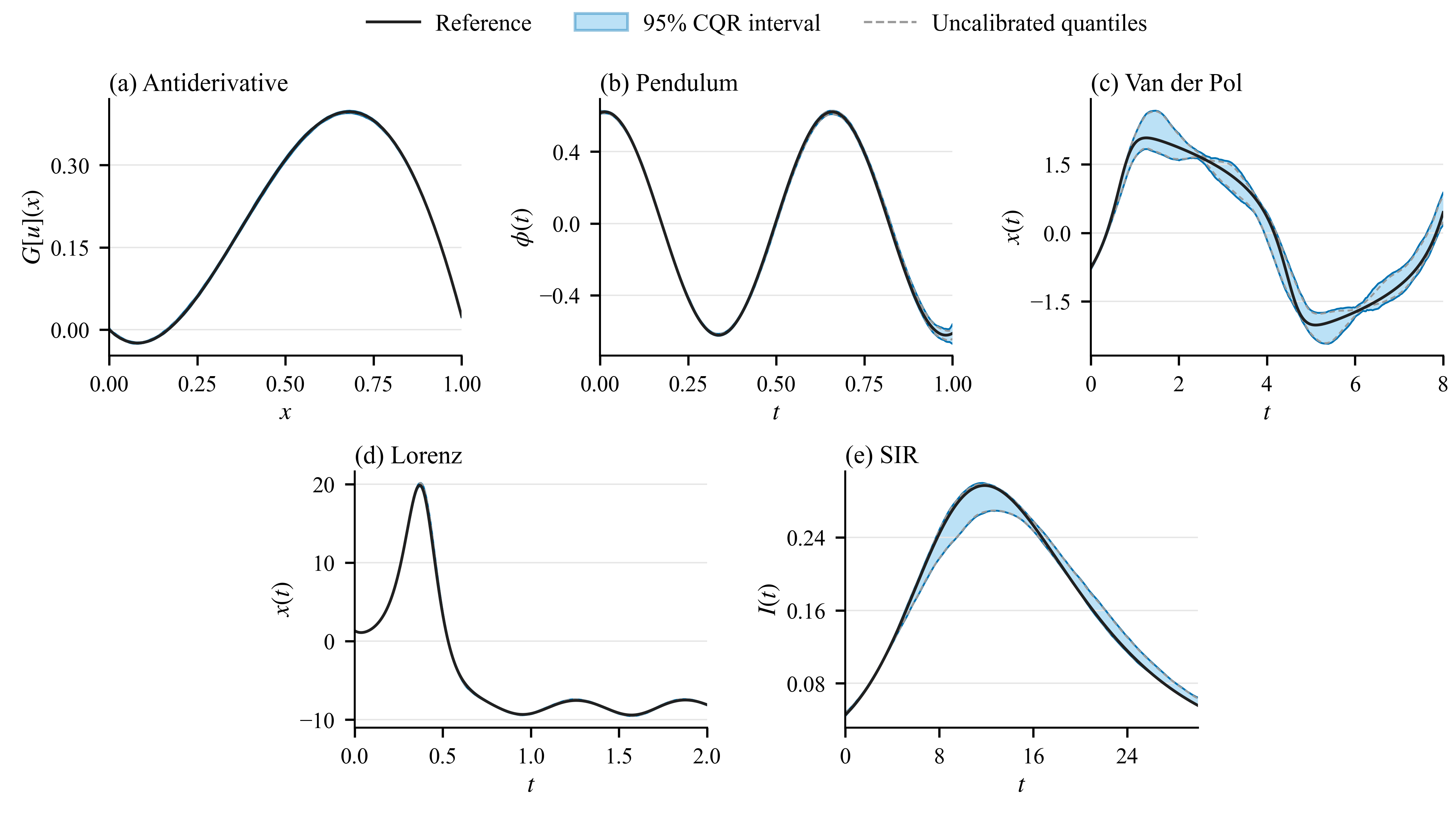}
\caption{Test trajectories of the ODE benchmark with 95\% CQR prediction intervals (shaded) and the uncalibrated quantiles (dashed).}
\label{fig:ode_uq}
\end{figure}

\FloatBarrier
\noindent\meetingrev{\textbf{Conformal uncertainty quantification.}} A quantile model is trained with the same data and settings and calibrated with $n_{\mathrm{cal}}=1000$ additional samples per operator on 256 equally spaced points of each interval, and evaluated on 1000 additional test samples per operator.
Table~\ref{tab:ode_uq} and Fig.~\ref{fig:ode_uq} show that calibration raises the PICP from 83.83--92.15\% to 95.12--95.91\%.
The width increases by 4.8--19.4\% for the four dynamical systems and by a factor of about three for the antiderivative, whose uncalibrated intervals are too narrow; the 95\% bootstrap confidence interval (4000 resamples) of the calibrated antiderivative PICP is 95.01--96.75\%.

\begin{table}[!htbp]
\footnotesize
\centering
\caption{Uncertainty quantification on the ODE benchmark at the nominal level of 95\%. PICP (\%) and NMPIW as in Eq.~\eqref{eq:picp}, with 1000 test samples per operator.}
\label{tab:ode_uq}
\renewcommand{\arraystretch}{1.25}
\begin{tabular}{l c c c c}
\toprule
& \multicolumn{2}{c}{PICP (\%)} & \multicolumn{2}{c}{NMPIW} \\
\cmidrule(lr){2-3}\cmidrule(lr){4-5}
Operator & Uncalibrated & CQR & Uncalibrated & CQR \\
\midrule
Antiderivative & 83.83 & 95.91 & 0.0072 & 0.0232 \\
Pendulum & 89.72 & 95.81 & 0.0419 & 0.0500 \\
Van der Pol & 89.55 & 95.44 & 0.4008 & 0.4394 \\
Lorenz & 92.15 & 95.12 & 0.0415 & 0.0435 \\
SIR & 91.42 & 95.51 & 0.1249 & 0.1348 \\
\bottomrule
\end{tabular}
\end{table}

\FloatBarrier
\subsection[Ablation settings]{\meetingrev{Ablation settings}}
\label{app:ablation}

\meetingrev{All variants in Table~\ref{tab:ode_core_ablation} use the same data split. For the top-2 gate, we retain the two largest weights in Eq.~\eqref{eq:gate} and renormalize them to sum to one. During training, gradients flow through both the renormalized weights and the full softmax gate. The relative MSE divides the squared error for each sample by the squared norm of its reference curve. The Sobolev loss adds to the MSE a term with weight 0.05 that measures the mean squared difference between predicted and reference slopes. These slopes are computed by finite differences on standardized outputs with respect to the normalized query coordinate.}

\meetingrev{Joint training uses all five operators from the first epoch. The curriculum introduces the operators sequentially. Round-robin pretraining cycles through the operators, using one per epoch for the first third of training, and then trains jointly. The three schedules use the same number of optimizer updates.}

\FloatBarrier
\subsection{Adaptation to operators unseen during training}
\label{app:adaptation}

We test whether a model trained on four operators can be extended to a fifth operator with few trainable parameters.
In two separate experiments, Van der Pol or the pendulum is excluded from training; the model is trained for 800 epochs on the other four operators, and then adapted to the excluded operator for another 800 epochs.
The embedding $\mathbf e_{\mathrm{new}}$ and projection $\mathbf P_{\mathrm{new}}$ of the new operator are reserved at construction and remain at their initial values during the first stage.
We compare four strategies:
\emph{head-only fine-tuning} trains only $\mathbf e_{\mathrm{new}}$ and $\mathbf P_{\mathrm{new}}$;
\emph{LoRA}~\cite{hu2022lora} additionally trains low-rank updates $\mathbf W\mapsto\mathbf W+\frac{\lambda_{\mathrm{LoRA}}}{r}\mathbf B_{\mathrm L}\mathbf A_{\mathrm L}$ of all linear layers in the branch ($r=4$, $\lambda_{\mathrm{LoRA}}=8$) and in the trunk, including FiLM layers, gate, and parameter encoder ($r=8$, $\lambda_{\mathrm{LoRA}}=16$), with $\mathbf A_{\mathrm L}$ initialized by Kaiming uniform initialization and $\mathbf B_{\mathrm L}=\mathbf 0$; the LoRA updates are active only for the new operator, so that the predictions for the original operators are unchanged;
\emph{full fine-tuning} trains all parameters;
and \emph{single-operator training} trains the same architecture from a random initialization on the new operator only.
Joint training on all five operators serves as a reference.
Fine-tuning uses a 10-epoch warm-up, cosine decay, and $\tau=0.3$; single-operator training uses the schedule of~\ref{app:ode_main}.

\begin{table}[!htbp]
\footnotesize
\centering
\caption{Adaptation to an operator excluded from training (relative $L^2$ test errors in \%, one random initialization, 200 test samples per operator). \meetingrev{With 33,936 trainable parameters, LoRA reduced the relative $L^2$ test error by more than half for each held-out operator compared with updating only its embedding and projection.}}
\label{tab:adaptation}
\renewcommand{\arraystretch}{1.25}
\begin{tabular}{l r c c}
\toprule
Strategy & Trainable parameters & Van der Pol & Pendulum \\
\midrule
Joint training on five operators (reference) & 189,760 & \best{8.20} & \best{1.90} \\
LoRA & 33,936 & 9.75 & 2.76 \\
Head-only fine-tuning & 4,128 & 20.35 & 24.96 \\
Full fine-tuning & 173,248 & 11.70 & 2.05 \\
Single-operator training & 173,248 & 9.47 & 2.19 \\
\bottomrule
\end{tabular}
\end{table}

\FloatBarrier
\subsection{Gating statistics}
\label{app:gating}

\begin{figure}[H]
\centering
\includegraphics[width=0.82\textwidth]{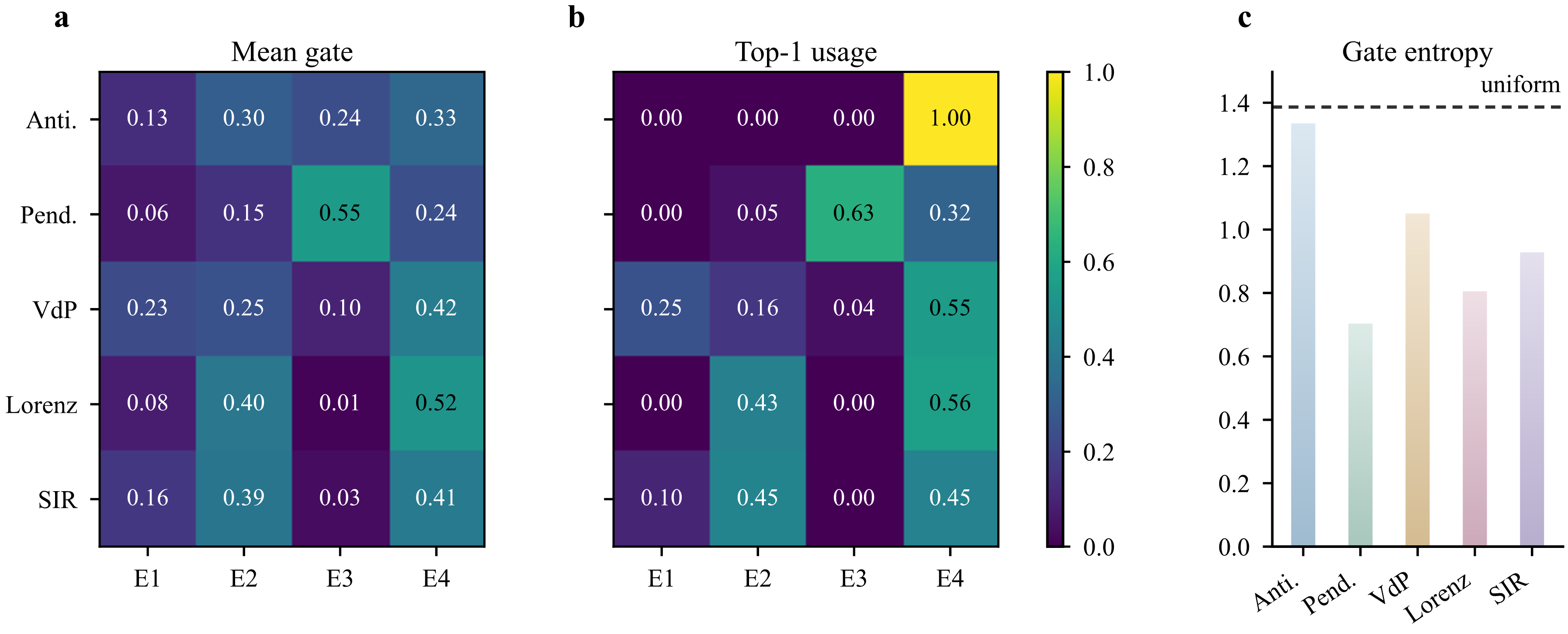}
\caption{Gating statistics of the ODE model: (a) mean gating weights $\bar g_{m,k}$, (b) top-1 frequencies $\hat\pi_{m,k}$, and (c) mean gating entropy $\mathcal H_m$; the dashed line marks the entropy $\log4$ of uniform weights.}
\label{fig:gating_stats}
\end{figure}

For completeness, we report statistics of the gating weights of the ODE model.
For the test set $\mathcal D_m$ of operator $m$, we compute the mean gating weight $\bar g_{m,k}=|\mathcal D_m|^{-1}\meetingrev{\sum_{i\in\mathcal D_m}g_k(\mathbf v(m,\boldsymbol\theta_i))}$, the frequency $\hat\pi_{m,k}$ with which expert $k$ receives the largest weight, and the mean gating entropy $\mathcal H_m=-|\mathcal D_m|^{-1}\sum_{\mathcal D_m}\sum_k g_k\log g_k$.
In Figure~\ref{fig:gating_stats}, all antiderivative test samples have the same gate weights because the operator has no physical parameter. E4 ranks first for every sample but receives only about one third of the total weight. The mixture is therefore fairly even across the four experts, with entropy close to the maximum of $\log 4$. The pendulum has more concentrated weights, with E3 receiving the largest mean weight. The entropy shown in the figure is computed for each sample and then averaged over the test set. During training, the load-balancing term encourages the experts to receive similar average weights across a batch. \meetingrev{In Table~\ref{tab:ode_core_ablation}, the learned linear gate gave a lower error across operators than uniform weights. Increasing the load-balancing coefficient from the weak setting at the same final temperature raised this error.}

\begin{figure}[H]
\centering
\includegraphics[width=0.78\textwidth]{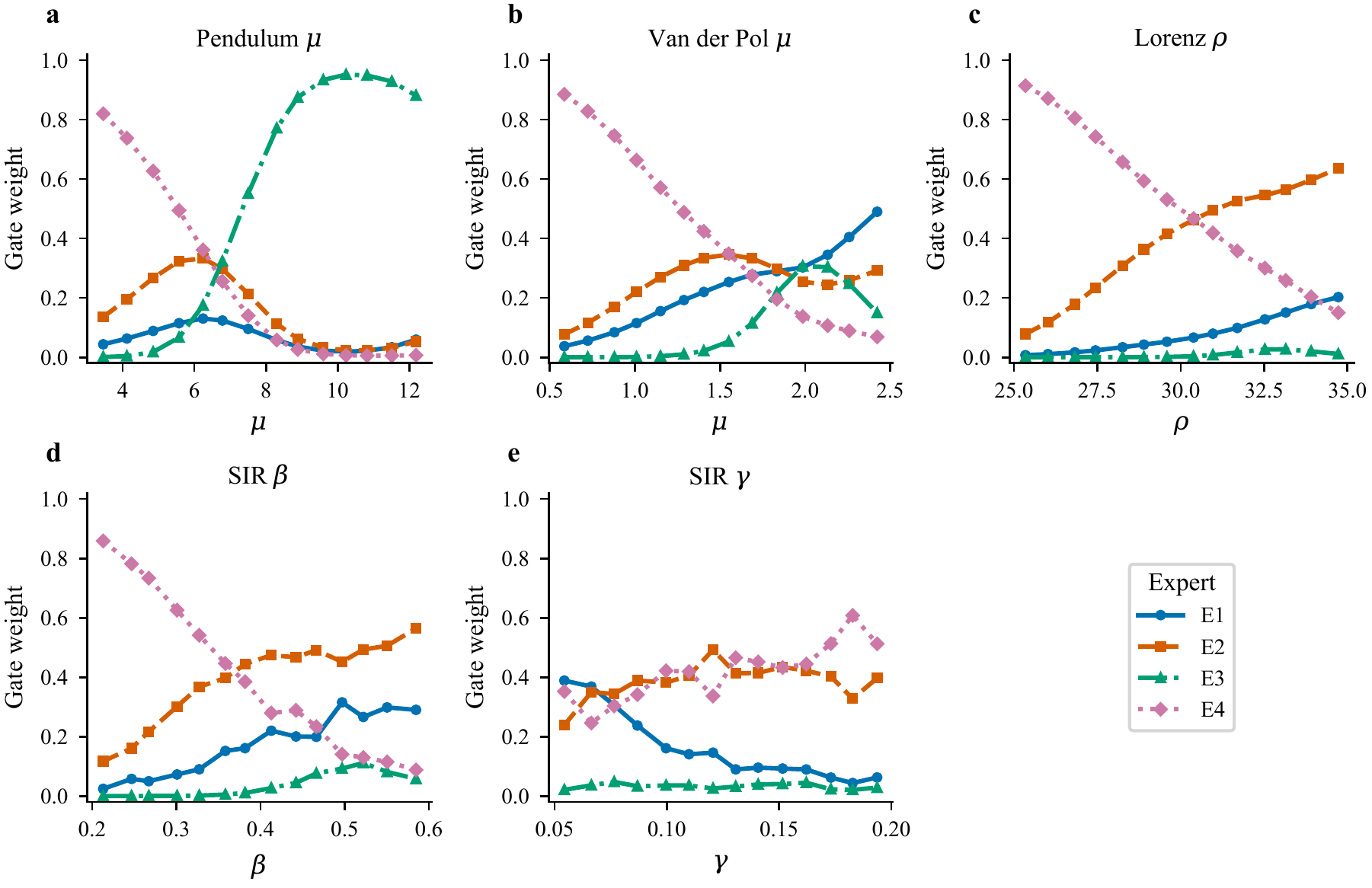}
\caption{Mean gating weights versus the physical parameters of the ODE operators, computed over the 200 test samples in 14 equal-width bins.}
\label{fig:gating_params}
\end{figure}

Figure~\ref{fig:gating_params} shows how the expert mixture varies with physical parameters within an operator family. \meetingrev{For the pendulum, the shift in gate weights reported in Section~\ref{sec:ode_architecture} accompanies a shorter characteristic oscillation time as $\mu$ increases.} In the Van der Pol equation, $\mu$ controls the strength of the state-dependent damping. E4 has the largest mean weight in the low-$\mu$ bins, and E1 has the largest in the high-$\mu$ bins.

\end{document}